\documentclass{article} %
\usepackage{iclr2027_conference,times}

\usepackage{amsmath,amsfonts,bm}

\def\eqref#1{equation~\ref{#1}}

\def\1{\bm{1}}

\DeclareMathAlphabet{\mathsfit}{\encodingdefault}{\sfdefault}{m}{sl}
\SetMathAlphabet{\mathsfit}{bold}{\encodingdefault}{\sfdefault}{bx}{n}

\usepackage{hyperref}
\usepackage{url}

\usepackage{booktabs}       %
\usepackage{amsfonts}       %
\usepackage{nicefrac}       %
\usepackage{microtype}      %
\usepackage{xcolor}         %
\newcommand{\rev}[1]{\textcolor{black}{#1}}
\usepackage{graphicx}
\usepackage{algorithm}
\usepackage{algpseudocode}
\usepackage{float}
\usepackage{amsmath}
\usepackage{bbm}

\title{
\parbox{\textwidth}{
\centering
Plan Globally, Act Locally:\\
Adaptive Segment Forecasting for\\
Long-Horizon Human Mobility
}
}

\author{
\makebox[\dimexpr\textwidth-2\tabcolsep\relax][c]{%
\begin{tabular}[t]{@{}c@{}}
\textbf{Yuxi Wang$^{1}$ \quad
Haoyu He$^{1}$ \quad
Yu Zheng$^{2}$ \quad
Guanghui Min$^{3}$} \\[3pt]
\textbf{Chen Chen$^{3}$ \quad
Jundong Li$^{3}$ \quad
Jing Du$^{4}$ \quad
Qi R. Wang$^{1*}$} \\[8pt]
\normalfont $^{1}$Northeastern University \quad
$^{2}$Massachusetts Institute of Technology \\
\normalfont $^{3}$University of Virginia \quad
$^{4}$University of Florida \\[6pt]
\normalfont\footnotesize\texttt{\{wang.yuxi4, q.wang\}@northeastern.edu} \\
\end{tabular}%
}
}

\iclrfinalcopy %
\renewcommand{\headrulewidth}{0pt}
\begin{document}

\maketitle

\begingroup
\renewcommand{\thefootnote}{*}
\footnotetext{Corresponding author: 
\texttt{q.wang@northeastern.edu}}
\endgroup

\begin{abstract}
Long-horizon human mobility forecasting must predict a user's future movements over multiple days without accumulating errors from repeated short-horizon rollouts.
Human mobility has a natural hierarchy: people make high-level plans across days, while their movements appear as fine-grained location choices over time.
Following the principle of planning globally and acting locally, we propose \textbf{PlanCAD} (Plan--Critic Adaptive Diffusion) for long-horizon human mobility forecasting.
PlanCAD uses daily plan tokens to capture long-horizon structure and segment-level generation to produce slot-level location predictions.
Specifically, PlanCAD uses a large language model (LLM)-based mobility backbone to encode historical trajectories into day-level representations, and a learnable planner generates future daily plan tokens from these representations.
A critic scores candidate execution horizons using plan-level and trajectory-level statistics, deciding whether to predict a longer segment or replan earlier.
Given the selected plan, a diffusion actor refines future mobility representations in the LLM hidden space and maps them to location predictions.
Experiments on real-world mobility datasets show that PlanCAD improves 7-to-7 Acc@3 on Kumamoto from 50.09\% to 51.10\% over the strongest baseline, with consistent gains on Sapporo and Hiroshima.
Ablation studies and analysis further show that complementary critic features support adaptive horizon selection, while plan-conditioned generation improves multi-day forecasting stability.
\end{abstract}

\section{Introduction}
\label{sec:intro}
Long-horizon mobility forecasting fails in two characteristic ways: predictors that roll out one day at a time accumulate errors as each prediction becomes the input to the next, while predictors that commit to a fixed multi-day window must choose that window before knowing whether the current context supports it.
Both failure modes leave the same question unanswered: how far ahead should the model forecast before updating its context and replanning?
Human mobility is up to 93\% predictable in aggregate yet varies substantially in fine-grained location choices~\cite{doi:10.1126/science.1177170}, reflecting a hierarchy in which people make high-level plans across days while their movements unfold as slot-level choices over time.
A person may commute, shop, or visit leisure places repeatedly across days, yet visit them in different orders, at different times, or interleaved with different stops.
Long-horizon forecasting therefore requires both capturing this multi-day regularity and deciding, at each step, how far the current context can be trusted.

Most existing methods were designed for short horizons, and their long-horizon extensions usually rely on either recursive rollout or fixed-length prediction.
Mobility forecasting methods, including Markov and probabilistic models \cite{QIAO201899}, recurrent networks \cite{feng2018deepmove}, attention-based models \cite{yang2022getnext}, graph-based models \cite{zhang2025mobility}, and recent LLM-based models, have achieved strong performance on next-location and next-day prediction by modeling temporal regularity and spatial dependency \cite{he2025rhythm,gong2024mobilityllm}.
However, extending these short-horizon predictors to multiple future days is non-trivial. 
A common strategy is recursive rollout, which repeatedly feeds predicted locations back into the historical context, but this can amplify early errors over time. 
Another strategy is direct fixed-window prediction, which generates a pre-defined future horizon in one pass, but the horizon length is fixed before inference and may not match the reliability of the current context \cite{nie2023patchtst, wang2024timemixer}. 
Recent segment-level, block-based, or diffusion-style generators reduce the number of recursive updates by predicting larger future units, yet they still typically rely on a fixed segment length \cite{rasul2021autoregressive,yuan2024diffusion,Long2025UniMob}. 
Since the reliable forecasting length may vary across users, days, and contexts, these strategies can either update too frequently through one-day rollout or commit to an unreliable future segment when the context becomes uncertain. 
These strategies therefore leave a key question unresolved: how far should the model forecast from the current context?

This question highlights two complementary considerations for long-horizon mobility forecasting. 
At a coarse scale, daily routines provide structure for future mobility across days. 
At a fine scale, location choices remain context-dependent, making the reliable forecasting length vary across situations. 
Together, these considerations motivate a ``plan globally, act locally'' view: planning future day-level structure, evaluating candidate segment horizons, and generating slot-level predictions locally.

Following this view, we propose \textbf{PlanCAD} (Plan--Critic Adaptive Diffusion), a Plan--Critic--Act framework for long-horizon human mobility forecasting. 
Given historical trajectories, PlanCAD uses an LLM-based mobility backbone to obtain day-level representations, from which a learnable planner produces future latent daily plan tokens. 
These plan tokens provide coarse multi-day structure without directly committing to all future slot-level locations. 
To determine how far the current plan should be used, a critic evaluates candidate execution horizons using plan-level and trajectory-level statistics. 
Conditioned on the selected horizon and its corresponding plan, a diffusion \cite{ho2020denoising} actor refines future mobility representations in the LLM hidden space and maps them to slot-level location predictions. 
In this way, PlanCAD connects global planning, adaptive horizon evaluation, and local generation within a unified long-horizon forecasting framework.

Our main contributions are summarized as follows:
\begin{itemize}
    \item 
    We propose \textbf{PlanCAD}, a long-horizon mobility forecasting framework that explicitly couples plan-level structure with adaptive segment execution, moving beyond both repeated one-day rollout and fixed-horizon prediction.

    \item 
    We introduce horizon-aware plan conditioning and a supervised critic that selects among candidate plan segments using plan-level and trajectory-level statistics, thereby determining how far the model forecasts before updating the prediction.

    \item 
    We design a plan-conditioned diffusion actor that refines future mobility representations in the LLM hidden space and maps them to location logits, preserving slot-level prediction detail while using latent daily plan tokens as high-level guidance.

    \item 
    We evaluate PlanCAD on real-world multi-day mobility forecasting tasks and show gains in forecasting accuracy and geographical consistency. 
    The analysis further suggests that reliable long-horizon forecasting requires combining trajectory regularity with plan.
\end{itemize}

\section{Related Work}
\paragraph{Mobility and Time-series Forecasting.}
Recent mobility and time-series forecasting has progressed from context-aware next-location prediction to transferable and generative modeling. CMHSA captures temporal, spatial, and user-level dependencies with contextual self-attention \cite{hong2023cmhsa}, while DSTPP models spatio-temporal event uncertainty via diffusion \cite{Yuan2023DSTPP}. PMT pretrains trajectory representations for mobility tasks \cite{Wu2024PMT}, COLA separates shared and city-specific factors for cross-city simulation \cite{wang2024cola}, and ST-MoE-BERT uses mixture-of-experts routing for cross-city transfer \cite{He2024STMoEBERT}. Other forecasters improve sequence modeling through patching \cite{nie2023patchtst}, multi-periodicity \cite{Wu2023TimesNet}, inverted tokenization \cite{liu2024itransformer}, multiscale mixing \cite{wang2024timemixer}, test-time adaptation \cite{Han2025AdaMove}, trajectory-flow diffusion \cite{Long2025UniMob}, location tokenization \cite{Chen2025QTMob}, conditional diffusion \cite{long2025one}, uncertainty modeling \cite{shen2026tsgdiff,yuan2024diffusion}, non-stationarity handling \cite{Liu2025TimeBridge}, and sparse scaling \cite{Shi2025TimeMoE}. These methods improve forecasting and generation, but most focus on next-location prediction, short-horizon continuation, or fixed-granularity forecasting. They therefore do not directly address multi-day rollout degradation, where errors accumulate over time.

\paragraph{LLM-based Mobility and Foundation Forecasting.}
A more recent line uses LLMs or foundation models for mobility and long-horizon forecasting. LLM-Mob adapts prompted LLMs to time-aware mobility prediction \cite{wang2023would}, Mobility-LLM reprograms check-in sequences with intention memory \cite{gong2024mobilityllm}, AgentMove uses memory and world knowledge for zero-shot mobility reasoning \cite{Feng2025AgentMove}, and MoveFM-R adds language-based reflection \cite{meng2025movefm}. RHYTHM introduces hierarchical temporal tokenization with a frozen LLM backbone \cite{he2025rhythm}, while Time-LLM maps time series into a frozen LLM interface \cite{jin2024timellm}. Foundation forecasters such as Chronos, TimesFM, Moirai, and Timer-XL show the benefit of pretraining and long-context modeling \cite{Ansari2024Chronos,Das2024TimesFM,Woo2024Moirai,Liu2025TimerXL}. However, these methods usually view the future as a fixed-unit output stream, without separating high-level planning, plan-conditioned execution, and adaptive replanning. PlanCAD addresses this gap with a Plan--Critic--Act framework.

\section{Problem Formulation}

\paragraph{Long-horizon mobility forecasting.}
Let \(\mathcal{X}_{1:T} = \{x_1, x_2, \ldots, x_T\}\) denote a user's historical mobility trajectory, where each record \(x_i = (t_i, l_i)\) contains the timestamp and location. The location \(l_i\) belongs to a finite location set \(\mathcal{L}\). Let \(H\) denote the number of time slots in one day and \(K\) denote the forecasting horizon in days. Given a future timestamp sequence
\(
\mathcal{T}^{(K)}_{T+1:T+KH}
=
\{t_{T+1}, t_{T+2}, \ldots, t_{T+KH}\},
\)
our goal is to predict the corresponding future location sequence
\(
\mathcal{Y}^{(K)}_{T+1:T+KH}
=
\{l_{T+1}, l_{T+2}, \ldots, l_{T+KH}\}.
\)

Long-horizon forecasting is commonly handled by one-day autoregressive rollout or fixed-horizon prediction. The former accumulates feedback errors, while the latter cannot adapt how far the model should execute before replanning. We analyze both limitations in Appendix~\ref{app:rollout-analysis}.

\paragraph{\rev{Adaptive segment-level forecasting.}}
\rev{We forecast the next $K$ days one segment at a time. Let $R$ denote the number of days remaining, initially $K$, and let $K_{\mathrm{seg}}$ be the maximum segment length in days. At each step, the critic selects a length $k^\star$ from the feasible candidates $k \in \{1,\ldots,\min(K_{\mathrm{seg}},R)\}$. Each candidate $k$ has an associated plan condition $\mathcal{P}^{(k)}$. Given the current trajectory history, the selected plan $\mathcal{P}^{(k^\star)}$, and the future timestamps for that segment, the actor predicts the next $k^\star H$ locations. We use these predictions to advance the history, update $R \leftarrow R-k^\star$, and repeat until $R=0$.}
\label{sec:method}

\begin{figure}[t]
  \centering
  \vspace{-5mm}
  \includegraphics[width=\linewidth]{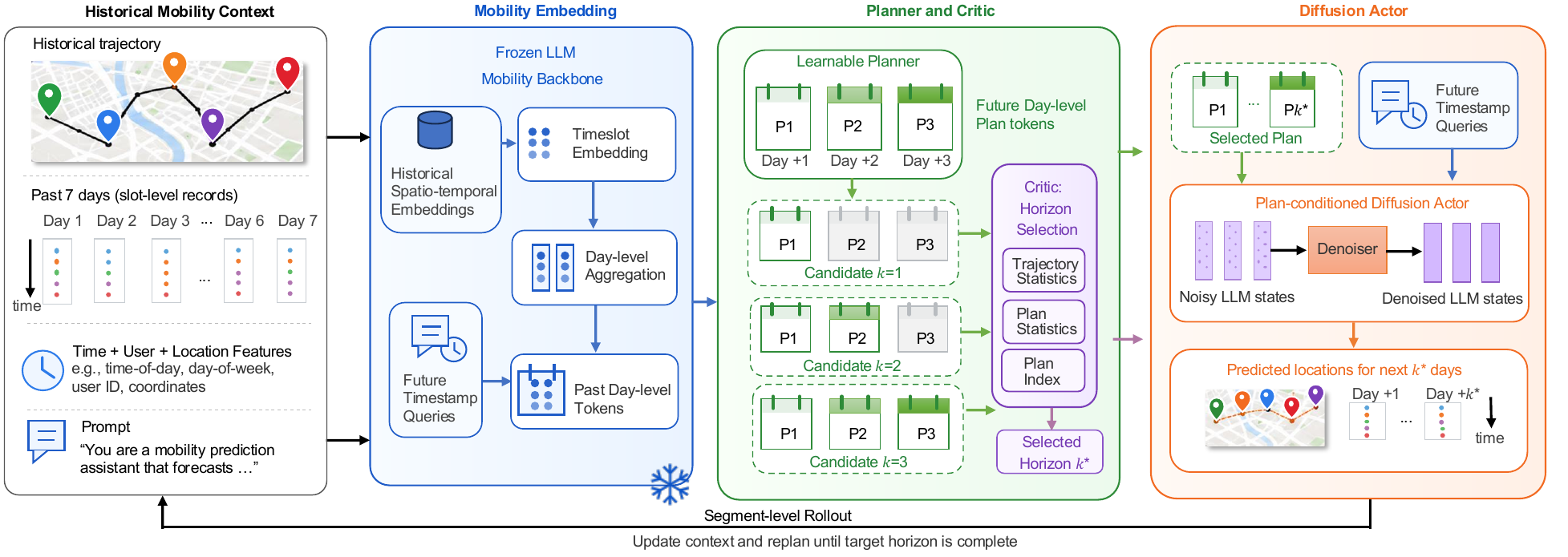}
  \vspace{-5mm}
  \caption{Overview of PlanCAD.
Given a historical mobility window, PlanCAD builds day-level mobility tokens, generates future plan tokens, selects an adaptive execution horizon with a critic, and uses a plan-conditioned diffusion actor to predict the next segment.
The segment is appended to the context and the process repeats until the target horizon is completed.}
  \label{fig:framework}
  \vspace{-5mm}
\end{figure}
\section{Method}

In this section, we introduce PlanCAD by decomposing long-horizon forecasting into three stages: planning future day-level intentions, selecting an execution horizon, and generating locations.

\subsection{Overview: Plan--Critic--Act}
Figure~\ref{fig:framework} illustrates the proposed Plan--Critic--Act framework for long-horizon mobility forecasting.
Given the current historical window, the mobility representation backbone converts historical records into day-level tokens and encodes known future timestamps into temporal queries, providing shared context for planning, horizon selection, and generation.
The planner produces future daily plan tokens on a fixed segment canvas.
For each candidate execution horizon, a masked plan keeps the selected plan tokens and suppresses unselected future tokens.
The critic scores these candidate horizons using trajectory, plan, and horizon features, and selects the execution length for the next segment.
Conditioned on the selected plan and future timestamp queries, the diffusion actor refines the future segment in the frozen LLM hidden space and projects the denoised representations to location logits.
This procedure is repeated until the target forecasting horizon is completed.

\subsection{Mobility Representation Backbone}
\label{sec:4.2MobilityRepresentationBackbone}
We use an LLM-based mobility backbone to convert structured mobility records into contextual representations for planning and generation. Each historical record is encoded from temporal attributes and observed spatial attributes, while future slots are encoded only from known temporal attributes.
Specifically, the historical sequence is first mapped into time-slot representations by an embedding module \(\mathrm{Embed}(\cdot)\), and then grouped into \(M=T/H\) historical days, where \(H\) is the number of slots per day. \rev{A daily aggregation module \(\mathrm{DayAgg}(\cdot)\) produces structural
day-level tokens:}
\[
\rev{
E_{1:M}^{\mathrm{str}}
=
\mathrm{DayAgg}\bigl(\mathrm{Embed}(\mathcal{X}_{1:T})\bigr).
}
\]
\rev{We denote the day-level tokens enriched with historical prompt embeddings
by \(E_{1:M}\).}
For future prediction, since future locations are unknown, we encode only known future temporal attributes into query embeddings:
\[
Q^{(k)}=\mathrm{TimeEnc}(\mathcal{T}^{(k)}).
\]
Here, \(\mathrm{Embed}(\cdot)\), \(\mathrm{DayAgg}(\cdot)\), and \(\mathrm{TimeEnc}(\cdot)\) denote the historical spatio-temporal encoder, the slot-to-day aggregation module, and the future temporal query encoder, respectively. \rev{We enrich the historical day-level tokens with offline prompt-derived semantic embeddings computed by a frozen LLM.} Details of the modules and prompt templates are provided in Appendix~\ref{app:backbone-details}.

\subsection{Horizon-aware Planning and Critic Selection}

\rev{Let \(S_{1:M}^{\mathrm{hist}}\) denote the daily LLM prompt embeddings of the historical window. A learnable-query cross-attention planner \citep{vaswani2017attention} generates future daily plan tokens from these embeddings:}
\[
\rev{P_{1:K_{\mathrm{seg}}}=\mathrm{Planner}(S_{1:M}^{\mathrm{hist}}).}
\]
\rev{Each \(P_j\) represents the high-level mobility plan for the \(j\)-th future day.}

For a candidate execution horizon \(k\), we construct a horizon-specific plan by keeping the first \(k\) plan tokens and setting the remaining \(K_{\mathrm{seg}}-k\) tokens to zero:
\[
\mathcal{P}^{(k)} = \mathrm{Mask}(P_{1:K_{\mathrm{seg}}}, k).
\]
Here, \(\mathrm{Mask}(\cdot,k)\) denotes horizon masking over daily plan tokens. This keeps the planning canvas fixed while preventing the actor from conditioning on unselected future plan tokens.

The critic evaluates each candidate horizon through a two-step scoring process. First, a feature extractor \(\Phi(\cdot)\) constructs a candidate-level feature vector from the current mobility context, the masked plan, and the horizon index:
\[
\phi_k=\Phi(\mathcal{X}_{1:T},\mathcal{P}^{(k)},k),
\quad
k\in\{1,\ldots,\min(K_{\mathrm{seg}},R)\}.
\]
Here, \(\phi_k\) summarizes both trajectory-level context features and plan-level statistics for the candidate horizon \(k\). Then, a learned critic scorer \(C_\psi(\cdot)\), as an MLP, maps this feature vector to a scalar score:
\[
s_k
=
C_\psi(\phi_k).
\]
The scores \(s_k\) are later supervised by segment-level prediction quality and used to select the execution horizon during rollout. Implementation details of the planner, horizon masking, feature extractor \(\Phi\), and critic scorer \(C_\psi\) are provided in Appendix~\ref{app:planner-critic-details}.

\subsection{Plan-conditioned Diffusion Actor}

\rev{Given a candidate horizon \(k\), the actor aligns each daily plan token
with the \(H\) slots of its corresponding day. It adds the normalized
plan tokens to the normalized temporal queries on the fixed
\(K_{\mathrm{seg}}\)-day canvas:}
\[
\rev{
\bar Q^{(k)}
=
\mathrm{Norm}(Q^{(K_{\mathrm{seg}})})
+
\mathrm{Norm}(\mathrm{Align}(\mathcal{P}^{(k)})),
}
\]
\rev{where \(\mathrm{Norm}\) denotes per-token \(\ell_2\) normalization.
We concatenate the historical day-level tokens with \(\bar Q^{(k)}\)
and apply a residual MLP before passing the sequence through the frozen LLM.
The LLM outputs at the future slots give the clean hidden states
\(U^{\mathrm{LLM}}_{1:K_{\mathrm{seg}}H}\).
The actor also uses cross-attention over the masked plan tokens to derive
the denoiser conditioning sequence \(C^{(k)}\) from \(\bar Q^{(k)}\).
Only the first \(kH\) slots are valid for the selected horizon.}
At diffusion timestep \(\tau\), the noisy hidden states are obtained as
\[
U^{(k)}_\tau
=
\sqrt{\bar{\alpha}_\tau}U^{\mathrm{LLM}}_{1:K_{\mathrm{seg}}H}
+
\sqrt{1-\bar{\alpha}_\tau}\epsilon,
\qquad
\epsilon\sim\mathcal{N}(0,I).
\]
The denoiser predicts noise given the plan-temporal sequence and segment plan summary:
\[
\hat{\epsilon}
=
D_\theta
\left(
U^{(k)}_\tau,\tau \mid C^{(k)}, \bar{\mathcal{P}}^{(k)}
\right),
\]
where \(D_\theta\) is the learnable denoising network, \(C^{(k)}\) provides slot-level plan-temporal conditioning,  and \(\bar{\mathcal{P}}^{(k)}\) denotes a segment-level summary of the plan condition.
During training, we use a progressive noise schedule that gradually increases the maximum diffusion timestep, stabilizing early hidden-space denoising.
At inference, we apply a single-step refinement to the hidden representations by sampling the noise once and applying the denoiser once:
\(
O^{(k)}
=
W_o \hat{U}^{(k)}_0+b_o,
\)
where \(W_o\) and \(b_o\) are trainable output projection parameters. The logits define the plan-conditioned predictive distribution:
\[
p_\theta
\left(
\mathcal{Y}^{(k)}
\mid
\mathcal{X}_{1:T},
\mathcal{P}^{(k)},
\mathcal{T}^{(k)}
\right)
=
\prod_{i=1}^{kH}
\mathrm{Cat}
\left(
l_{T+i};
\mathrm{softmax}(O^{(k)}_i)
\right).
\]
Here, \(\mathrm{Cat}(\cdot;\pi)\) denotes a categorical distribution with probabilities \(\pi\) over the location set \(\mathcal{L}\), and \(O^{(k)}_i\) is the location logit vector for future slot \(T+i\).
Details of plan-to-slot alignment, plan-temporal fusion, hidden-space diffusion, and the progressive noise schedule appear in Appendix~\ref{app:actor-details}.

\subsection{Learning and Segment-level Rollout}

The actor outputs location logits \(O^{(k)}_{1:K_{\mathrm{seg}}H}\) over the location set \(\mathcal{L}\), where \(O^{(k)}_{i,\ell}\) denotes the logit of location \(\ell\) at slot \(i\). For an executed horizon \(k\), only the first \(kH\) positions are valid, and the corresponding predicted segment is obtained from these logits as
\[
\hat{\mathcal{Y}}^{(k)}
=
\{\hat{y}_1,\ldots,\hat{y}_{kH}\},
\qquad
\hat{y}_i
=
\arg\max_{\ell\in\mathcal{L}} O^{(k)}_{i,\ell}.
\]
\rev{We use $k$ to index segment lengths, $k^{\mathrm{sup}}$ for the oracle label used to train the critic, and $k^\star$ for the horizon selected by the critic at inference. During training, we run the actor with each candidate's masked plan $\mathcal{P}^{(k)}$ on the same $K_{\mathrm{seg}}$-day canvas. We score each candidate by averaging the location cross-entropy against the ground-truth locations over its first $kH$ slots. The candidate with the lowest average loss defines $k^{\mathrm{sup}}$ for the current segment. The critic learns to predict this label, and the actor is trained on the valid slots of the selected segment.}

At test time, future labels are unavailable, so the oracle horizon \(k^{\mathrm{sup}}\) cannot be computed. The model instead selects the execution horizon using the learned critic:
\[
k^\star
=
\arg\max_{k\in\{1,\ldots,\min(K_{\mathrm{seg}},R)\}}
s_k,
\qquad
s_k=C_\psi(\Phi(\mathcal{X}_{1:T},\mathcal{P}^{(k)},k)).
\]
The actor then generates the corresponding \(k^\star\)-day segment in one forward pass. The historical window is advanced using the predicted locations, with spatial coordinates recomputed from the predicted location identifiers. The remaining horizon is updated as \(R\leftarrow R-k^\star\), and the procedure repeats until \(R=0\).
Detailed learning objectives are provided in Appendix~\ref{app:learning-objectives}, and the overall training and rollout procedures are summarized in Appendix~\ref{app:pipeline-pseudocode}. 

\subsection{Analysis: Computational Efficiency and Error Propagation}

\paragraph{Computational efficiency.}
Our efficiency comes from historical tokenization and segment-level execution. Day-level aggregation compresses the \(MH\) historical slots into \(M=T/H\) historical tokens, so a \(K_{\mathrm{seg}}\)-day segment is processed with attention length \(M+K_{\mathrm{seg}}H\) rather than \(MH+K_{\mathrm{seg}}H\), reducing the per-segment attention cost from \(\mathcal{O}((MH+K_{\mathrm{seg}}H)^2)\) to \(\mathcal{O}((M+K_{\mathrm{seg}}H)^2)\). In addition, for a \(K\)-day forecast, adaptive segment-level rollout requires \(S\) executions with \(\lceil K/K_{\mathrm{seg}}\rceil\leq S\leq K\), instead of \(K\) one-day executions. The resulting rollout cost is \(\mathcal{O}(S(M+K_{\mathrm{seg}}H)^2)\), reducing sequential model invocations and context updates while preserving slot-level future generation.

\paragraph{Error propagation.}
\rev{Executing multi-day segments reduces the number of times predicted
locations are fed back into the context.} As derived in Appendix~\ref{app:rollout-analysis}, in one-day rollout, errors can propagate through \(K\) daily feedback updates, with the simplified expansion
\(
e_K
\leq
\gamma^K e_0
+
\sum_{r=1}^{K}\gamma^{K-r}\epsilon_r
\), where \(\gamma\) denotes the error amplification factor.
In our method, the selected plan provides a shared condition within each segment, and the critic can shorten the execution horizon when long segment execution is unreliable. A selected \(k\)-day segment is generated in one pass and predictions are fed back only after the segment is completed, resulting in \(S\) segment-level feedback updates:
\(
e_S
\leq
\gamma^S e_0
+
\sum_{s=1}^{S}\gamma^{S-s}\epsilon_s
\).
Since \(S\leq K\), our method shortens the feedback chain through which early errors can propagate. 

\section{Experiments}

In this section, we evaluate PlanCAD on multi-day human mobility forecasting on real-world datasets.

\subsection{Experimental Setup}
\label{sec:5.1ExperimentalSetup}
\paragraph{Datasets.}
We evaluate PlanCAD on three real-world human mobility datasets from YJMob100K \cite{yabe2024yjmob100k}: Kumamoto, Sapporo, and Hiroshima.
Each day is divided into 48 half-hour slots, with chronological train/validation/test splits by day.
Dataset statistics are provided in Appendix~\ref{app:dataset-details}.

\paragraph{Evaluation metrics.}
We primarily evaluate location prediction with Accuracy@\(q\) (Acc@q), which measures whether the ground-truth location appears among the top-\(q\) predicted candidates. We also report MRR for ranking quality, DTW for spatial trajectory alignment, and BLEU for sequence-level overlap between predicted and ground-truth trajectories.
Acc@q and BLEU are reported in percentage (\%). Detailed metric definitions and reported \(q\) values are provided in Appendix~\ref{app:metric-details}.

\paragraph{Settings.}
We evaluate two long-horizon tasks: 7-to-3 and 7-to-7, where the model predicts the next 3 or 7 days from the past 7 days, respectively. Each future day contains 48 time slots. For PlanCAD, the maximum segment length is set to 3 days. 
All reported results are averaged over three independent runs with different random seeds.
Hyperparameters are selected based on validation performance, with computational resources and detailed settings reported in Appendix~\ref{app:experiment-details}.

\paragraph{Baselines.}

We compare PlanCAD with recurrent baselines, LSTM~\cite{hochreiter1997long} and DeepMove~\cite{feng2018deepmove}; transformer-based baselines, PatchTST~\cite{nie2023patchtst}, iTransformer~\cite{liu2024itransformer}, ST-MoE-BERT~\cite{He2024STMoEBERT}, PMT~\cite{Wu2024PMT}, CMHSA~\cite{hong2023cmhsa}, and COLA~\cite{wang2024cola}; and the LLM-based baseline Mobility-LLM~\cite{gong2024mobilityllm}.
Time-LLM~\cite{jin2024timellm} is included in the transferability and efficiency analysis and uses \href{https://huggingface.co/meta-llama/Llama-3.2-1B}{Llama-3.2-1B} as the pretrained backbone.
For fair comparison, we equip time-series models with the same spatio-temporal embeddings.
For methods designed for next-day prediction, we produce long-horizon forecasts through autoregressive rollout by appending each predicted day to the historical window.
Unless otherwise specified, each baseline follows its original publication and is assessed on identical input windows, forecasting horizons, and evaluation metrics.

\paragraph{Model variants.}
We evaluate several PlanCAD variants to isolate the effect of planning, horizon selection, critic design, diffusion refinement, and backbone choice.
To assess adaptive execution, we compare against fixed-horizon variants, \textsc{Fixed-1} and \textsc{Fixed-3}, which always execute one-day or three-day segments.
We also include \textsc{Oracle}, which follows the full PlanCAD configuration but directly uses the oracle-best candidate horizon.
For the actor, we evaluate \textsc{No-Plan}, \textsc{No-Diff}, \textsc{Matched-No-Diff} (a parameter-matched deterministic decoder), and \textsc{Random-Noise-Diff} to examine the roles of plan conditioning and hidden-space diffusion.
For critic design, \textsc{PlanCAD-Full} uses the hybrid critic, while \textsc{Critic-Plan}, \textsc{Critic-Traj}, and \textsc{Critic-Horizon} isolate different candidate features for horizon scoring.
Finally, we test different frozen LLM backbones, denoted as \textsc{PlanCAD-Llama-3B}, \textsc{PlanCAD-Qwen-1.5B}, \textsc{PlanCAD-Gemma-2B}, and \textsc{PlanCAD-DeepSeek-1.5B}.
Detailed definitions of all variants are provided in Appendix~\ref{app:variant-details}.

\subsection{Overall Superiority and Component Analysis}
\label{sec:empirical-results}
\begin{table*}[!t]
\centering
\vspace{-5mm}
\caption{
Main forecasting results on three cities.
Acc@q is reported in percentage (\%) under 7-to-3 and 7-to-7 settings, where higher is better.
Results are averaged over three runs; standard deviations are omitted since all are $\leq 2\%$ \rev{(SD divided by the mean)}.
The \textbf{best} and \underline{second-best} results are highlighted.
}
\label{tab:main-long-horizon-results}
\resizebox{\textwidth}{!}{
\begin{tabular}{lcccccccccccc}
\toprule
& \multicolumn{4}{c}{Kumamoto}
& \multicolumn{4}{c}{Sapporo}
& \multicolumn{4}{c}{Hiroshima} \\
\cmidrule(lr){2-5}
\cmidrule(lr){6-9}
\cmidrule(lr){10-13}
& \multicolumn{2}{c}{7-to-3}
& \multicolumn{2}{c}{7-to-7}
& \multicolumn{2}{c}{7-to-3}
& \multicolumn{2}{c}{7-to-7}
& \multicolumn{2}{c}{7-to-3}
& \multicolumn{2}{c}{7-to-7} \\
\cmidrule(lr){2-3}
\cmidrule(lr){4-5}
\cmidrule(lr){6-7}
\cmidrule(lr){8-9}
\cmidrule(lr){10-11}
\cmidrule(lr){12-13}
Model
& Acc@1 & Acc@3
& Acc@1 & Acc@3
& Acc@1 & Acc@3
& Acc@1 & Acc@3
& Acc@1 & Acc@3
& Acc@1 & Acc@3 \\
\midrule
LSTM
& 24.07 & 44.03
& 22.01 & 39.75
& 23.05 & 39.37
& 20.16 & 34.51
& 23.18 & 40.78
& 20.34 & 36.10 \\

DeepMove
& 26.83 & 48.78
& 24.97 & 45.29
& 27.49 & 46.16
& 25.52 & 42.72
& 25.31 & 43.55
& 23.32 & 40.19 \\

PatchTST
& 26.64 & 48.11
& 26.15 & 48.04
& \textbf{30.00} & \textbf{50.12}
& \underline{29.16} & 48.84
& \underline{29.16} & \textbf{50.60}
& 28.02 & 48.79 \\

iTransformer
& 25.51 & 47.43
& 25.48 & 48.21
& 27.30 & 49.34
& 26.83 & 48.87
& 25.45 & 47.84
& 24.97 & 46.97 \\

ST-MoE-BERT
& 24.04 & 44.41
& 22.97 & 42.67
& 28.28 & 47.73
& 27.21 & 45.96
& 27.00 & 47.38
& 26.37 & 45.84 \\

PMT
& 27.53 & 50.30
& 26.68 & 48.79
& 28.50 & 48.35
& 27.40 & 46.39
& 27.72 & 48.81
& 26.81 & 47.18 \\

COLA
& 27.54 & 49.28
& 27.42 & 49.52
& 29.47 & \underline{49.68}
& 28.97 & \underline{48.90}
& 29.06 & \underline{50.55}
& \underline{28.73} & \underline{50.18} \\

CMHSA
& \textbf{28.56} & \underline{50.41}
& \underline{27.91} & \underline{50.09}
& 28.87 & 48.92
& 27.94 & 47.55
& 28.27 & 49.55
& 27.68 & 48.55 \\

Mobility-LLM
& 20.41 & 37.93
& 16.03 & 30.14
& 22.23 & 38.19
& 21.54 & 35.98
& 23.01 & 45.60
& 21.21 & 39.04 \\

\midrule
PlanCAD-Full
& \underline{28.02} & \textbf{50.43}
& \textbf{28.50} & \textbf{51.10}
& \underline{29.84} & 49.26
& \textbf{29.40} & \textbf{50.42}
& \textbf{30.86} & 50.08
& \textbf{30.30} & \textbf{50.94} \\
\bottomrule
\end{tabular}
}
\vspace{-3mm}
\end{table*}

\paragraph{Accuracy}
\label{sec:main-results}
Table~\ref{tab:main-long-horizon-results} shows that PlanCAD-Full achieves competitive slot-level accuracy across all three cities, with clearer advantages in the challenging 7-to-7 setting.
On Kumamoto, it achieves the best Acc@3 under 7-to-3 and the best Acc@1/Acc@3 under 7-to-7, improving over the strongest baseline from 27.91\% to 28.50\% in Acc@1 and from 50.09\% to 51.10\% in Acc@3.
\rev{Across three independent training runs per model, both 7-to-7 gains over autoregressive CMHSA met the 0.05 threshold in separate two-sided Welch $t$-tests (Table~\ref{tab:kumamoto-seed-accuracy}).}
On Sapporo, PlanCAD-Full achieves the second-best Acc@1 under 7-to-3 and the best Acc@1/Acc@3 under 7-to-7, while on Hiroshima it achieves the best Acc@1 under both horizons and the best Acc@3 under 7-to-7.
These results suggest that PlanCAD-Full becomes more advantageous as the horizon increases.
Unlike CMHSA or Mobility-LLM, PlanCAD-Full combines daily plan guidance with critic-guided horizon selection for adaptive long-horizon forecasting.
\rev{Appendix~\ref{app:lead-day-analysis} shows that PlanCAD-Full outperforms both direct multi-day baselines in aggregate Acc@1 and Acc@3, and leads both CMHSA variants on multiple forecast days in the 7-to-7 setting.}

\paragraph{Geographical Evaluation.}
Table~\ref{tab:geographical-results} reports MRR, BLEU, and DTW under 7-to-3 and 7-to-7 settings in Appendix~\ref{appdix:GeographicalEvaluation}.
PlanCAD-Full achieves competitive geographical and ranking performance without explicitly optimizing for these metrics.
Under 7-to-3, it achieves the best MRR on Hiroshima (0.4153) and the second-best on Kumamoto (0.4042).
\rev{Under 7-to-7, PlanCAD-Full achieves the best MRR on Sapporo (0.4114) and Hiroshima (0.4181), and ranks third in both MRR (0.4115) and BLEU (16.73) on Kumamoto.}
These results show that the benefits of adaptive planning extend beyond slot-level accuracy to long-horizon ranking and geographical consistency.

\begin{table}[!t]
\centering
\vspace{-5mm}
\caption{
Component ablation on Kumamoto under the 7-to-3 forecasting setting.
We report accuracy, geographical consistency, and efficiency.
Acc@q, MRR, and BLEU are reported in percentage (\%).
Training and inference time are measured in seconds per 200 users.
Higher is better for Acc@q, MRR, and BLEU; lower is better for DTW and runtime.
The \textbf{best} and \underline{second-best} results are highlighted.
}
\label{tab:ablation-results}
\resizebox{\linewidth}{!}{
\begin{tabular}{lcccccccc}
\toprule
Model
& Acc@1
& Acc@3
& Acc@5
& MRR
& BLEU
& DTW
& Training
& Inference \\
\midrule

\textsc{Oracle}
& 27.98
& \underline{50.43}
& 56.85
& 40.39
& \underline{13.95}
& 5668
& 1675
& 77.98 \\

\textsc{Fixed-1}
& \underline{28.10}
& 50.15
& 56.78
& 39.96
& 12.51
& 5875
& 1650
& 94.31 \\

\textsc{Fixed-3}
& 25.27
& 45.46
& 51.73
& 36.46
& 10.97
& 8983
& 1210
& \underline{62.42} \\

\textsc{Random-Noise-Diff}
& 0.50
& 1.26
& 1.82
& 1.14
& 0.05
& 32583
& \textbf{574}
& \textbf{40.58} \\

\textsc{Matched-No-Diff}
& \textbf{28.27}
& \textbf{50.87}
& \textbf{56.93}
& \textbf{40.64}
& 13.50
& \textbf{5508}
& 2241
& 79.59 \\

\textsc{No-Diff}
& 27.95
& 50.15
& 56.67
& 40.33
& 13.36
& 5659
& \underline{1082}
& 66.78 \\

\textsc{No-Plan}
& 25.70
& 48.60
& 56.10
& 38.42
& 11.24
& \underline{5585}
& 1342
& 76.94 \\

\midrule
\textsc{PlanCAD-Full}
& 28.02
& \underline{50.43}
& \underline{56.86}
& \underline{40.42}
& \textbf{13.99}
& 5667
& 1669
& 74.43 \\

\bottomrule
\end{tabular}
}
\vspace{-5mm}
\end{table}

\begin{table*}[!t]
\centering
\caption{
Critic feature ablation on Kumamoto with Llama-1B.
We report accuracy and geographical consistency.
Acc@q, MRR, and BLEU are reported in percentage (\%).
Higher is better for Acc@q, MRR, and BLEU; lower is better for DTW.
The \textbf{best} and \underline{second-best} results are highlighted.
}
\label{tab:critic-feature-ablation}
\resizebox{\textwidth}{!}{
\begin{tabular}{lcccccc|cccccc}
\toprule
Model & \multicolumn{6}{c|}{7-to-3}
& \multicolumn{6}{c}{7-to-7} \\
\cmidrule(lr){2-7}
\cmidrule(lr){8-13}
\textsc{Critic-}
& Acc@1 & Acc@3 & Acc@5 & MRR & BLEU & DTW
& Acc@1 & Acc@3 & Acc@5 & MRR & BLEU & DTW \\
\midrule

\textsc{Plan}
& 28.04
& \textbf{50.91}
& \textbf{57.32}
& \textbf{40.57}
& 13.78
& \textbf{5486}
& 28.31
& 51.08
& \textbf{58.34}
& 41.01
& \textbf{17.09}
& 5472 \\

\textsc{Traj}
& \textbf{28.08}
& \underline{50.67}
& \underline{57.03}
& 40.45
& \textbf{14.31}
& 5580
& \underline{28.40}
& \textbf{51.39}
& \textbf{58.34}
& \underline{41.12}
& \underline{17.06}
& \underline{5463} \\

\textsc{Horizon}
& \underline{28.05}
& 50.55
& 56.90
& \underline{40.46}
& 13.91
& \underline{5508}
& 28.29
& 51.09
& 57.94
& 40.95
& 16.39
& \textbf{5387} \\

\midrule
\textsc{PlanCAD-Full}
& 28.02
& 50.43
& 56.86
& 40.42
& \underline{13.99}
& 5667
& \textbf{28.50}
& \underline{51.10}
& \underline{58.32}
& \textbf{41.15}
& 16.73
& 5480 \\

\bottomrule
\end{tabular}
}
\vspace{-5mm}
\end{table*}

\paragraph{Component Ablation.}
Table~\ref{tab:ablation-results} shows the contribution of the Plan--Critic--Act design.
The fixed-horizon variants highlight the need for adaptive execution: \textsc{Fixed-1} maintains strong accuracy but has the longest inference time, while \textsc{Fixed-3} is faster but drops to 25.27\% Acc@1 and 45.46\% Acc@3.
PlanCAD-Full achieves comparable performance to the oracle selector, matching its 50.43\% Acc@3 while improving Acc@5, MRR, and BLEU.
Removing plan conditioning reduces Acc@1 from 28.02\% to 25.70\% and BLEU from 13.99\% to 11.24\%, confirming the value of plan guidance.
\textsc{Matched-No-Diff} performs better on several metrics, while PlanCAD-Full achieves the best BLEU, highlighting complementary behavior between deterministic decoding and diffusion refinement.

\rev{We further evaluated diffusion refinement across diffusion timesteps, under injected latent perturbations, and in standard rollouts. Accuracy remained relatively stable at small to moderate timesteps, and the diffusion actor retained higher Acc@1 and Acc@3 than its parameter-matched counterpart under strong perturbations. In standard forecasting, PlanCAD-Full achieved higher day-3 Acc@1 in the 7-to-3 setting and higher accuracy at users' most frequently visited locations in the 7-to-7 setting. The day-3 advantage also appeared when both models replanned from the same earlier predictions. 
Taken together, these results support our choice of diffusion refinement for its robustness to strong latent perturbations and its gains on later forecasts and frequently visited locations in standard rollouts.
Appendix~\ref{app:diffusion-analysis} provides the experimental settings and full results.}

\subsection{Understanding Adaptive Horizon Selection}
\label{sec:adaptive-horizon-analysis}

\begin{figure}
    \centering
    \vspace{-5mm}
    \includegraphics[width=\linewidth]{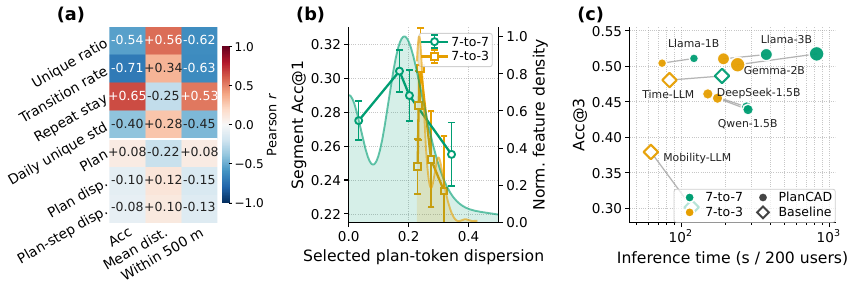}
    \vspace{-6mm}
    \caption{
Analysis of PlanCAD behavior.
(a) Pearson correlation between critic-related features and geographical metrics, where darker red indicates stronger positive correlation and darker blue indicates stronger negative correlation.
(b) Binned segment-level Acc@1 over selected plan-token dispersion; markers show bin means, error bars denote $\pm1$ standard error.
(c) Accuracy--efficiency trade-off across PlanCAD backbones and baselines; higher and further left indicates better accuracy and faster inference. Gray lines are visual guides for related models/settings.
}
    \label{fig:result}
    \vspace{-5mm}
\end{figure}

\paragraph{Feature Correlations.}
To understand how the critic chooses execution horizons, we first analyze the correlation between candidate statistics and forecasting quality in Figure~\ref{fig:result}(a).
Trajectory-level statistics are more informative: transition rate is negatively correlated with Acc and Within-500m accuracy (\(-0.71\) and \(-0.63\)), while repeat stay shows positive correlations (\(0.65\) and \(0.53\)).
This suggests that frequent transitions make long-horizon prediction harder, whereas repeated stays provide stronger regularity.
Plan-level dispersion features show weaker correlations, indicating that they are insufficient alone but can still offer complementary uncertainty cues.
This motivates a hybrid critic that combines plan statistics with recent trajectory regularity.

\paragraph{Critic Feature Ablation.}
Table~\ref{tab:critic-feature-ablation} examines the effect of critic features on forecasting performance.
For 7-to-3, the plan-only critic performs strongly, achieving the best Acc@3 (50.91\%), Acc@5 (57.32\%), MRR (40.57\%), and DTW (5486), while the trajectory-based critic achieves the best Acc@1 (28.08\%) and BLEU (14.31\%).
For 7-to-7, PlanCAD-Full provides balanced performance, achieving the best Acc@1 (28.50\%) and MRR (41.15\%), while remaining close to the best Acc@3 and Acc@5.
The trajectory-based critic leads in Acc@3, the plan-only critic achieves the best BLEU, and the horizon-based critic obtains the lowest DTW.
\rev{In Sapporo and Hiroshima, the hybrid critic achieves higher BLEU and lower DTW than the horizon-based critic in the 7-to-3 setting (Table~\ref{tab:critic-features-cross-city}). Based on these trajectory-level gains and the hybrid critic's leading Acc@1 and MRR on Kumamoto 7-to-7, we use it as the default in PlanCAD-Full.}

\paragraph{Critic-selected Plan Behavior.}
We study the selected plans in Figure~\ref{fig:result}(b) to understand how plan-level signals shape adaptive horizon selection; statistical details are provided in Appendix~\ref{app:dispersion}.
The dispersion differs across settings: 7-to-7 covers a wider range, while 7-to-3 concentrates around \(0.23\)--\(0.32\) and rarely falls below \(0.2\).
This suggests that dispersion has horizon-dependent meanings.
For 7-to-3, similar plan tokens provide limited evidence for distinguishing short segments, so the critic favors locally actionable plans with sufficient day-to-day variation.
For 7-to-7, low dispersion can instead indicate stable mobility intentions over a longer rollout, making a broader range acceptable when recent trajectory context is regular.

The accuracy curve further shows that dispersion is non-monotonic.
For 7-to-7, Acc@1 rises from about \(27.5\%\) at low dispersion to about \(30.5\%\) around \(0.17\), then falls to about \(25.5\%\) above \(0.34\).
Moderate dispersion reflects day-to-day variation, while excessive dispersion indicates scattered future intentions and lower reliability.
For 7-to-3, the narrower range and larger error bars indicate that dispersion is less separable for short segments.
Overall, plan-level statistics provide horizon-dependent uncertainty cues, but reliable adaptive selection still requires trajectory-level context.

\paragraph{\rev{Execution Strategies and Critic Behavior.}}
\rev{To assess how execution horizon selection affects forecasting, we compare four execution strategies on Kumamoto 7-to-7 using the same checkpoint within each seed. All four strategies achieve similar cross-entropy over the full seven-day rollout. Appendix~\ref{app:execution-strategies} reports this comparison and shows that FIXED-3 improves Acc@1 over FIXED-1 on Sapporo and Hiroshima 7-to-3. Appendix~\ref{app:critic-decisions} reports which horizons the learned critic selects at test time, how its choices compare with the local oracle's at shared decision points, and how oracle labels change during training.}

\subsection{Transferability and Efficiency.}
We evaluate PlanCAD's transferability and efficiency across frozen LLM backbones.
Figure~\ref{fig:result}(c) shows that Llama- and Gemma-based variants achieve the strongest accuracy-efficiency trade-off.
In the 7-to-3 setting, \textsc{Gemma-2B} achieves the highest Acc@3 of 51.04\%, while \textsc{Llama-1B} reaches a comparable 50.43\% with much lower inference time.
This suggests that stronger backbones can improve prediction quality, but the gain is not always proportional to the added computational cost.
In the 7-to-7 setting, \textsc{Llama-1B} achieves a competitive Acc@3 of 51.10\% and BLEU of 16.73\% with only 122.79 seconds per 200 users, outperforming Time-LLM (48.63\%) and Mobility-LLM (30.14\%) in Acc@3.
Although \textsc{Llama-3B} achieves strong accuracy, its larger parameter scale leads to a less favorable efficiency trade-off.
Overall, these results show that PlanCAD transfers across LLM backbones and can operate effectively with lightweight frozen models.

\section{Conclusion and Limitations}
\label{sec:conclusion}
We propose PlanCAD, a long-horizon mobility forecasting framework.
PlanCAD uses daily plan tokens to represent coarse multi-day intentions, a critic to choose the execution horizon, and a diffusion actor to generate local slot-level predictions.
Experiments show that PlanCAD outperforms state-of-the-art methods and is especially effective as the forecasting horizon increases.
The analysis further suggests that reliable long-horizon forecasting requires combining trajectory regularity with plan: moderate plan variation supports multi-day execution.

\paragraph{Limitations.} PlanCAD still has several limitations.
First, its performance can vary with the choice and quality of the frozen LLM backbone, suggesting that better mobility-oriented backbone adaptation may further improve robustness.
Second, although adaptive segment execution improves inference efficiency, training PlanCAD is more expensive than training simple recurrent or transformer baselines due to the additional planner, critic, and diffusion modules.
Third, the critic is currently trained with supervised segment-level oracle signals; future work could explore reinforcement learning or online feedback to learn adaptive horizon policies more directly.

\subsection*{AI use statement}

In this work, we used generative AI tools for implementing methods and assisting with translation.
For method implementation, generative AI assisted with modifying, debugging, and refining code based on the authors' specified methods.
We have not used generative AI tools for other tasks with required disclosure, and the rest of the required disclosure tasks are not applicable to this work.
Additionally, we used generative AI tools for creating and editing software code, drafting parts of the research paper, summarizing and analyzing existing literature,
sourcing and searching for information, editing the research paper to improve readability, and identifying relevant literature.
We have reviewed all AI-assisted work.
AI-assisted code was reviewed and tested for correctness by the authors, and AI-assisted writing and literature-related content was reviewed and verified against the relevant sources.
We take responsibility for the final content of this work, including text, claims or artifacts produced with the aid of generative AI.

\subsection*{Ethics statement}

This work uses anonymized human mobility data, where individuals are represented only by anonymous identifiers and no personally identifying information is available.
Nevertheless, mobility trajectories are inherently privacy-sensitive, and fine-grained movement patterns may reveal information about individuals or communities.
Mobility models may also inherit biases in the underlying data and could be misused for surveillance, profiling, or individual tracking.
Accordingly, practical use should employ appropriate access control, privacy protection, and fairness safeguards.
Our work is intended for mobility forecasting research and should not be used to identify or track individuals or support high-stakes decisions about them.

\subsection*{Reproducibility statement}
We use publicly available mobility datasets and pretrained model backbones.
We provide detailed descriptions of the PlanCAD architecture, training procedure, and inference pipeline in the main paper and appendix.
The appendix further reports implementation details, hyperparameter settings, dataset preprocessing and evaluation protocols, as well as definitions of the model variants used in our ablation studies.
We report results over multiple random seeds for the main experiments and specify the experimental settings for additional analyses.

\subsection*{Acknowledgments}
This work is supported by the National Science Foundation (NSF) under Grant Nos. 2125326 and 2402438. 
Any opinions, findings, conclusions, or recommendations expressed in the paper are those of the authors and do not necessarily reflect the views of the funding agencies.

\bibliography{iclr2027_conference}
\bibliographystyle{iclr2027_conference}

\appendix

\section{Extended Related Work}
\label{sec:ExtendedRelatedWork}

\paragraph{Human Mobility Prediction.}
Human mobility prediction aims to infer future locations from historical trajectories by capturing recurring routines, temporal periodicity, spatial dependency, and user-specific preferences. 
Early Markov and probabilistic models characterize mobility as transitions between locations, but their limited memory makes it difficult to represent long-range and multi-scale patterns. 
Recurrent neural networks and attention-based models improve sequential modeling by learning dependencies across historical visits, while transformer-based methods further enhance long-range temporal reasoning. 
Graph-based models complement these approaches by modeling spatial relations among locations and interactions between users and places. 
Together, these methods have achieved strong performance on next-location and next-day prediction tasks. 
However, they are mostly designed for short-horizon forecasting, and extending them to multiple future days usually requires an external strategy.

\paragraph{Long-Horizon Mobility Forecasting.}
To obtain long-horizon mobility forecasts, existing studies commonly rely on three types of extension strategies: recursive rollout, direct fixed-window prediction, and segment-level or block-based generation. 
Recursive rollout repeatedly applies a next-location or next-day predictor and feeds the predicted locations back into the input context. 
Although simple and model-agnostic, this strategy can amplify early errors over time because later predictions are conditioned on previously generated results. 
Direct fixed-window prediction avoids such repeated feedback by generating a pre-defined future horizon in one pass, but the horizon length is fixed before inference and may not match the reliability of the current context. 
Segment-level or block-based generation provides a third strategy by predicting future mobility in larger temporal units rather than fully step by step; diffusion-style generators and block-wise sequence models are representative examples of this direction. 
This can reduce the number of recursive updates, but the segment or block length is typically fixed before inference. 
Overall, these strategies lack an explicit mechanism for deciding how far the current forecast should be trusted before replanning.

\paragraph{LLM-Based Mobility Modeling.}
LLMs have emerged as general-purpose foundation models and have been successfully adapted beyond natural language to various sequential domains, including time series forecasting and human mobility modeling. 
Freezing pretrained LLM backbones entirely has emerged as an alternative to parameter-efficient fine-tuning, with recent work repurposing these models as sequential representation extractors that lower computational overhead.
In mobility forecasting, LLM-based models typically combine temporal tokenization, prompt-based conditioning, and trajectory-specific embeddings to encode historical trajectories and future temporal queries. 
Such designs are effective for capturing recurring routines, periodic patterns, and long-range dependencies in human movement. 
Nevertheless, they mainly focus on representation learning and short-horizon or fixed-horizon prediction, without explicitly deciding how future daily plans should be selected and executed over long horizons.

\section{Analysis of Rollout Strategy Limitations}
\label{app:rollout-analysis}
\paragraph{Autoregressive rollout and error propagation.}
Most mobility forecasting models are trained for a short horizon and extended to longer horizons by autoregressive rollout. Let \(\mathcal{X}^{(0)}=\mathcal{X}_{1:T}\) be the initial context. A one-day predictor first generates
\(\hat{\mathcal{Y}}^{(1)}=\{\hat{x}_{T+1},\ldots,\hat{x}_{T+H}\}=f(\mathcal{X}^{(0)},\mathcal{T}^{(1)},1)\).
To predict the following days, the oldest \(H\) records are removed after each step and the generated day is appended back to the input context. Therefore, before predicting the \(k\)-th future day, the context is
\[
\mathcal{X}^{(k-1)}
=
\{x_{(k-1)H+1},\ldots,x_T,
\hat{x}_{T+1},\ldots,\hat{x}_{T+(k-1)H}\},
\quad (k-1)H<T.
\]
The \(k\)-th day is then predicted as
\[
\hat{\mathcal{Y}}^{(k)}
=
\{\hat{x}_{T+(k-1)H+1},\ldots,\hat{x}_{T+kH}\}
=
f(\mathcal{X}^{(k-1)},\mathcal{T}^{(1)}_k,1).
\]
Here the last argument remains \(1\), since autoregressive rollout repeatedly applies a one-day predictor. This shows that, as \(k\) increases, the original prefix \(\{x_1,\ldots,x_{(k-1)H}\}\) is replaced by generated records \(\{\hat{x}_{T+1},\ldots,\hat{x}_{T+(k-1)H}\}\). When \((k-1)H=T\), the original history is completely shifted out and the model conditions entirely on its own generated trajectory. Thus, an early prediction error is not only an output error but also becomes part of the input for later predictions, leading to error propagation across rollout steps.

To make this feedback effect explicit, let \(e_r\) denote the context error after the \(r\)-th daily update, \(\epsilon_r\) denote the prediction error introduced at that update, and \(\gamma\) denote the amplification factor from existing context error to later prediction error. A simplified recurrence for one-day rollout is
\[
e_r \leq \gamma e_{r-1}+\epsilon_r,
\qquad r=1,\ldots,K.
\]
Unrolling this recurrence over \(K\) daily updates gives
\[
e_K
\leq
\gamma^K e_0
+
\sum_{r=1}^{K}\gamma^{K-r}\epsilon_r.
\]
This expression shows that errors introduced at early rollout steps can be repeatedly carried forward and amplified through subsequent daily context updates.

\subsection{Fixed-horizon prediction}

Another common strategy is to train a model with a fixed multi-day horizon \(K_f\):
\[
\hat{\mathcal{Y}}^{(K_f)}
=
f(\mathcal{X}^{(0)},\mathcal{T}^{(K_f)},K_f).
\]
This avoids updating the context after every single day, but it also fixes the execution length in advance. When \(K_f\) is small, the model still requires frequent feedback updates and may accumulate rollout errors. When \(K_f\) is large, the model must generate a long future segment even under high uncertainty, which can reduce prediction reliability. Moreover, if the remaining horizon is shorter than \(K_f\), the model must either generate unnecessary steps or rely on truncation.

\section{Model Detail}
\label{sec:ModelDetail}

\subsection{Mobility Representation Backbone Details}
\label{app:backbone-details}

This appendix details the representation modules used in the main text: \(\mathrm{Embed}(\cdot)\), \(\mathrm{DayAgg}(\cdot)\), and \(\mathrm{TimeEnc}(\cdot)\), as well as the prompt-derived semantic embeddings. The historical encoder \(\mathrm{Embed}(\cdot)\) maps each observed mobility record into a slot-level representation. The daily aggregation module \(\mathrm{DayAgg}(\cdot)\) converts slot-level representations into structural day-level tokens. The future temporal encoder \(\mathrm{TimeEnc}(\cdot)\) constructs structural query embeddings from known future temporal attributes without using future locations. \rev{We combine the structural historical day tokens with offline
prompt-derived semantic embeddings.}

\paragraph{Historical mobility embedding.}
Each historical record is represented as
\[
x_i=(u_i,\mathrm{tod}_i,\mathrm{dow}_i,c_i,l_i),
\]
where \(u_i\) is the user identifier, \(\mathrm{tod}_i\) and \(\mathrm{dow}_i\) denote time-of-day and day-of-week, \(c_i\) denotes spatial coordinates, and \(l_i\) is the discrete location identifier. We encode temporal and spatial-location attributes separately:
\[
z_i^{\mathrm{temp}}
=
\mathrm{Proj}_{\mathrm{temp}}
\left(
[
e_u(u_i);
e_{\mathrm{tod}}(\mathrm{tod}_i);
e_{\mathrm{dow}}(\mathrm{dow}_i)
]
\right),
\]
\[
z_i^{\mathrm{spat}}
=
\mathrm{Proj}_{\mathrm{spat}}
\left(
[
\phi_c(c_i);
e_l(l_i)
]
\right).
\]
Here, \(\mathrm{Proj}_{\mathrm{temp}}(\cdot)\) and \(\mathrm{Proj}_{\mathrm{spat}}(\cdot)\) are learnable MLP projections that map temporal and spatial-location features to the LLM hidden dimension. The historical time-slot embedding is obtained by combining these two components:
\[
z_i = z_i^{\mathrm{temp}} + z_i^{\mathrm{spat}}.
\]
In implementation, \(\phi_c(\cdot)\) projects both raw coordinates and their periodic transformations, e.g., sine and cosine features, to better represent spatial structure. Applying this encoder to all historical records gives
\[
Z_{1:T}=\mathrm{Embed}(\mathcal{X}_{1:T})=\{z_1,\ldots,z_T\}.
\]

\paragraph{Daily aggregation.}
Given \(T=MH\) historical time slots, we divide the historical sequence into \(M\) daily segments, each containing \(H\) slots. For the \(m\)-th historical day, the corresponding slot-level embeddings are
\[
Z_m=\{z_{(m-1)H+1},\ldots,z_{mH}\}.
\]
We use a hierarchical aggregation module to convert slot-level embeddings into day-level tokens. First, an intra-day attention block processes the \(H\) slot embeddings within each day:
\[
\widetilde{Z}_m=\mathrm{Attn}_{\mathrm{intra}}(Z_m).
\]
Then, a learnable pooling layer summarizes the \(H\) refined slot embeddings into a single day-level token:
\[
e_m=\mathrm{Pool}(\widetilde{Z}_m).
\]
After obtaining the preliminary daily tokens \(\bar{E}_{1:M}=\{e_1,\ldots,e_M\}\), we apply inter-day attention to capture cross-day dependencies:
\[
E^{\mathrm{str}}_{1:M}=\mathrm{Attn}_{\mathrm{inter}}(\bar{E}_{1:M}).
\]
Thus,
\[
E^{\mathrm{str}}_{1:M}=\mathrm{DayAgg}(Z_{1:T}).
\]
This aggregation captures within-day mobility patterns while preserving cross-day temporal structure. It also reduces the effective sequence length from \(T\) time slots to \(M\) day-level tokens before the representations are used by the LLM-based backbone and downstream modules.

\paragraph{Future temporal queries.}
For prediction, future timestamps are available but future locations are unknown. Therefore, for a candidate horizon \(k\), we encode only known future temporal attributes:
\[
q_j
=
\mathrm{Proj}_{\mathrm{fut}}
\left(
[
e_u(u);
e_{\mathrm{tod}}(\mathrm{tod}_{T+j});
e_{\mathrm{dow}}(\mathrm{dow}_{T+j})
]
\right),
\qquad j=1,\ldots,kH,
\]
where \(\mathrm{Proj}_{\mathrm{fut}}(\cdot)\) is a learnable projection network to the LLM hidden dimension. 
\rev{The future temporal query sequence is}
\[
\rev{
Q^{(k)}
=
\mathrm{TimeEnc}(\mathcal{T}^{(k)})
=
\{q_1,\ldots,q_{kH}\}.
}
\]
No future location identifiers or coordinates are used in constructing these structural future queries.

\paragraph{Prompt-derived semantic embeddings.}
In addition to structural spatio-temporal representations, we use prompt-derived semantic embeddings to provide high-level mobility context. These embeddings are computed offline using a frozen LLM and are combined with the corresponding structural historical day tokens. The LLM is not prompted online during training or rollout.

For each historical day \(m\), let
\[
X_m=\{x_{(m-1)H+1},\ldots,x_{mH}\}
\]
denote the mobility records within that day. We construct a trajectory-description prompt \(\mathrm{Prompt}_{\mathrm{hist}}(X_m)\) that summarizes the user's daily movement pattern, including time-stamped locations, key transitions, and major stay locations. The frozen LLM encodes this prompt, and we use the hidden state of the final token as the semantic embedding:
\[
S^{\mathrm{hist}}_m
=
\mathrm{SelectLast}
\left(
\mathrm{LLM}_{\mathrm{frozen}}
\left(
\mathrm{Prompt}_{\mathrm{hist}}(X_m)
\right)
\right).
\]
\rev{We normalize the structural day token and its prompt embedding
separately before adding them:}
\[
\rev{
E_m
=
\mathrm{Norm}(E_m^{\mathrm{str}})
+
\mathrm{Norm}(S_m^{\mathrm{hist}}),
\qquad m=1,\ldots,M.
}
\]
\rev{Here, \(\mathrm{Norm}\) denotes \(\ell_2\) normalization along the
feature dimension.}

\paragraph{\rev{Historical trajectory prompt template.}}

\begin{center}
\fbox{
\begin{minipage}{0.92\linewidth}
\textbf{Historical trajectory prompt}

\smallskip
\small
This is the trajectory of user \texttt{<User\_ID>} on day \texttt{<Day\_ID>} 
(\texttt{<Day\_of\_Week>}). The trajectory contains \texttt{<N>} records at fixed time intervals. 
The coordinate sequence is: \texttt{<time: (x, y)>}. 
Key transitions include: \texttt{<transition summary>}. 
Main stay locations include: \texttt{<stay summary>}.
\end{minipage}
}
\end{center}

\subsection{Planner and Critic Details}
\label{app:planner-critic-details}

\paragraph{Learnable-query planner.}
\rev{Given the daily LLM prompt embeddings \(S_{1:M}^{\mathrm{hist}}\in\mathbb{R}^{M\times d}\), the planner generates \(K_{\mathrm{seg}}\) future daily plan tokens on a fixed segment canvas.} We introduce \(K_{\mathrm{seg}}\) learnable future-day query
vectors
\[
R_{1:K_{\mathrm{seg}}}
=
\{r_1,\ldots,r_{K_{\mathrm{seg}}}\},
\qquad
r_j\in\mathbb{R}^{d},
\]
where each \(r_j\) is a trainable query vector used to extract the plan token
for the \(j\)-th future day and \(d\) is the LLM hidden dimension. \rev{The future-day queries attend to the historical prompt embeddings through multi-head attention:}
\[
\rev{
H^{\mathrm{plan}}_{1:K_{\mathrm{seg}}}
=
\mathrm{MHA}\bigl(
Q=R_{1:K_{\mathrm{seg}}},
K=S_{1:M}^{\mathrm{hist}},
V=S_{1:M}^{\mathrm{hist}}
\bigr).
}
\]
where \(\mathrm{MHA}(\cdot)\) denotes multi-head attention. We then apply a
Transformer-style residual update with layer normalization and a feed-forward
network:
\[
\tilde{P}_{1:K_{\mathrm{seg}}}
=
\mathrm{LN}
\left(
R_{1:K_{\mathrm{seg}}}
+
H^{\mathrm{plan}}_{1:K_{\mathrm{seg}}}
\right),
\]
\[
P_{1:K_{\mathrm{seg}}}
=
\tilde{P}_{1:K_{\mathrm{seg}}}
+
\mathrm{FFN}_{\mathrm{plan}}(\tilde{P}_{1:K_{\mathrm{seg}}}).
\]
Here, \(\mathrm{LN}(\cdot)\) denotes layer normalization, and
\(\mathrm{FFN}_{\mathrm{plan}}\) is a two-layer MLP with hidden dimension \(4d\),
GELU activation, and dropout. The resulting \(P_j\in\mathbb{R}^{d}\) is the
unmasked plan token for the \(j\)-th future day.

\paragraph{Horizon masking.}
For a candidate execution horizon \(k\), we use a fixed
\(K_{\mathrm{seg}}\)-day planning canvas and mask future plan tokens beyond the
candidate horizon:
\[
\mathcal{P}^{(k)}
=
\mathrm{Mask}(P_{1:K_{\mathrm{seg}}},k),
\qquad
\mathcal{P}^{(k)}_j
=
\begin{cases}
P_j, & j\leq k,\\
\mathbf{0}, & j>k.
\end{cases}
\]
Thus, \(\mathcal{P}^{(k)}\in\mathbb{R}^{K_{\mathrm{seg}}\times d}\) always has
the same length, while only the first \(k\) daily plan tokens remain nonzero.
Here, \(P_{1:K_{\mathrm{seg}}}\) denotes the unmasked planner output, whereas
\(\mathcal{P}^{(k)}\) denotes the candidate-specific plan condition used by
subsequent modules.

\paragraph{Candidate plan statistics.}
The hybrid feature extractor \(\Phi(\cdot)\) combines plan-level statistics and
historical trajectory statistics, as detailed below. For each candidate horizon
\(k\), the feature extractor summarizes the candidate-specific plan condition
\(\mathcal{P}^{(k)}\) into scalar statistics. Let
\(\bar{\mathcal{P}}^{(k)}\) denote the mean of the nonzero plan tokens:
\[
\bar{\mathcal{P}}^{(k)}
=
\frac{1}{k}\sum_{j=1}^{k}\mathcal{P}^{(k)}_j
=
\frac{1}{k}\sum_{j=1}^{k} P_j.
\]
We use the normalized horizon length
\[
r_k=\frac{k}{K_{\mathrm{seg}}},
\]
the norm of the plan summary
\[
n_k=\|\bar{\mathcal{P}}^{(k)}\|_2,
\]
the within-plan token dispersion
\[
d_k^{\mathrm{tok}}
=
\frac{1}{k}\sum_{j=1}^{k}
\left\|\mathcal{P}^{(k)}_j-\bar{\mathcal{P}}^{(k)}\right\|_2,
\]
and the stepwise variation between consecutive daily plan tokens
\[
d_k^{\mathrm{step}}
=
\begin{cases}
\frac{1}{k-1}\sum_{j=1}^{k-1}
\left\|\mathcal{P}^{(k)}_{j+1}-\mathcal{P}^{(k)}_j\right\|_2, & k>1,\\
0, & k=1.
\end{cases}
\]
Together, these features describe the candidate horizon length, the magnitude
of its plan representation, the consistency of plan tokens within the segment,
and the day-to-day variation of the plan.

\paragraph{Historical trajectory statistics.}
We also extract lightweight trajectory statistics from the current historical
window to describe recent mobility patterns. Let
\(l_{1:T_{\mathrm{valid}}}\) denote the historical location sequence after
removing padding tokens, where \(T_{\mathrm{valid}}\) is the number of valid
historical slots. We use \(\mathrm{Unique}(\cdot)\) to denote the set of
distinct location identifiers in a sequence. The historical location diversity
is computed as
\[
u_{\mathrm{hist}}
=
\frac{|\mathrm{Unique}(l_{1:T_{\mathrm{valid}}})|}{T_{\mathrm{valid}}}.
\]
The transition rate is computed as
\[
\rho_{\mathrm{trans}}
=
\frac{1}{T_{\mathrm{valid}}-1}
\sum_{i=2}^{T_{\mathrm{valid}}}
\mathbbm{1}(l_i\neq l_{i-1}),
\]
where \(\mathbbm{1}(\cdot)\) is the indicator function. To capture stay
behavior, let \(\{\ell_1,\ldots,\ell_G\}\) be the run lengths of consecutive
identical locations in the historical sequence. The normalized mean stay
duration is
\[
\mu_{\mathrm{stay}}
=
\frac{1}{H}\cdot \frac{1}{G}\sum_{g=1}^{G}\ell_g.
\]
For each historical day \(m\), we compute the daily location diversity:
\[
u_m
=
\frac{|\mathrm{Unique}(l_{(m-1)H+1:mH})|}{H},
\]
and define the cross-day variability as
\[
\sigma_{\mathrm{day}}
=
\mathrm{Std}(u_1,\ldots,u_M),
\]
where \(\mathrm{Std}(\cdot)\) denotes the standard deviation. These statistics
capture whether the recent trajectory is repetitive, transition-heavy, or
variable across days, providing trajectory-level context for horizon scoring.

\paragraph{Critic feature extractor and scoring network.}
The critic uses a candidate feature extractor \(\Phi(\cdot)\) followed by an
MLP horizon scorer. For each candidate horizon \(k\), the feature extractor
constructs
\[
\phi_k
=
\Phi(\mathcal{X}_{1:T},\mathcal{P}^{(k)},k).
\]
In the hybrid setting, this feature vector is
\[
\phi_k
=
[
r_k,\,
n_k,\,
d_k^{\mathrm{tok}},\,
d_k^{\mathrm{step}},\,
u_{\mathrm{hist}},\,
\rho_{\mathrm{trans}},\,
\mu_{\mathrm{stay}},\,
\sigma_{\mathrm{day}}
].
\]
Here, \(r_k\) encodes the normalized horizon length; \(n_k\),
\(d_k^{\mathrm{tok}}\), and \(d_k^{\mathrm{step}}\) are plan-level statistics
derived from \(\mathcal{P}^{(k)}\); and \(u_{\mathrm{hist}}\),
\(\rho_{\mathrm{trans}}\), \(\mu_{\mathrm{stay}}\), and \(\sigma_{\mathrm{day}}\)
are trajectory-level statistics derived from the current historical window
\(\mathcal{X}_{1:T}\).

The critic score is
\[
s_k=C_\psi(\phi_k),
\]
where \(C_\psi\) is a three-layer MLP:
\[
h_1=\mathrm{ReLU}(W_1\phi_k+b_1),
\]
\[
h_2=\mathrm{ReLU}(W_2\,\mathrm{Dropout}(h_1)+b_2),
\]
\[
s_k=W_3\,\mathrm{Dropout}(h_2)+b_3.
\]
The critic is trained as a supervised horizon selector using the segment-level
oracle defined in Appendix~\ref{app:learning-objectives}.

\subsection{Plan-conditioned Diffusion Actor Details}
\label{app:actor-details}

\paragraph{Plan-to-slot alignment.}
For a candidate horizon \(k\), the masked plan condition
\(\mathcal{P}^{(k)}\in\mathbb{R}^{K_{\mathrm{seg}}\times d}\) contains one
daily plan token for each future day in the planning canvas, where \(d\) is the
LLM hidden dimension. To condition slot-level prediction, we expand daily plan
tokens to future time slots by assigning each daily plan token to the \(H\)
slots of the corresponding future day. For slot
\(i\in\{1,\ldots,K_{\mathrm{seg}}H\}\), let
\[
j(i)=\left\lceil \frac{i}{H}\right\rceil
\]
denote its future-day index. The aligned plan sequence is defined as
\[
\tilde{\mathcal{P}}^{(k)}_i
=
\mathcal{P}^{(k)}_{j(i)},
\qquad
i=1,\ldots,K_{\mathrm{seg}}H.
\]
Equivalently, \(\tilde{\mathcal{P}}^{(k)}_{1:K_{\mathrm{seg}}H}\) is obtained
by repeating each daily plan token for \(H\) consecutive slots. Thus, all slots
within the same future day share the same high-level plan token. Since
\(\mathcal{P}^{(k)}\) has already zeroed out plan tokens beyond horizon \(k\),
slots beyond the candidate horizon receive zero plan conditioning.

\paragraph{Plan-temporal fusion.}
Let \(Q^{(K_{\mathrm{seg}})}=\{q_1,\ldots,q_{K_{\mathrm{seg}}H}\}\) denote the
future temporal query sequence constructed from known future temporal
attributes.
\rev{We normalize each temporal query and its aligned plan token separately, then add them slot by slot:}
\[
\rev{
\bar q_i^{(k)}
=
\mathrm{Norm}(q_i)+\mathrm{Norm}(\tilde P_i^{(k)}),
\qquad i=1,\ldots,K_{\mathrm{seg}}H.
}
\]
\rev{Here, \(\mathrm{Norm}\) denotes \(\ell_2\) normalization along the feature dimension. Let \(\bar Q^{(k)}_{1:K_{\mathrm{seg}}H}=(\bar q_i^{(k)})_{i=1}^{K_{\mathrm{seg}}H}\). The actor uses the normalized sequence as queries and the normalized masked plan tokens as keys and values:}
\[
\rev{
H_{1:K_{\mathrm{seg}}H}^{\mathrm{actor},(k)}
=
\mathrm{MHA}_{\mathrm{actor}}\!\left(
Q=\mathrm{Norm}(\bar Q^{(k)}_{1:K_{\mathrm{seg}}H}),
K=\mathrm{Norm}(\mathcal{P}^{(k)}),
V=\mathrm{Norm}(\mathcal{P}^{(k)})
\right).
}
\]
We then apply a Transformer-style residual update:
\[
\rev{
C'^{(k)}_{1:K_{\mathrm{seg}}H}
=
\mathrm{LN}_{\mathrm{attn}}\!\left(
\mathrm{Norm}(\bar Q^{(k)}_{1:K_{\mathrm{seg}}H})
+
H^{\mathrm{actor},(k)}_{1:K_{\mathrm{seg}}H}
\right),
}
\]
\[
C^{(k)}_{1:K_{\mathrm{seg}}H}
=
C'^{(k)}_{1:K_{\mathrm{seg}}H}
+
\mathrm{FFN}_{\mathrm{actor}}(C'^{(k)}_{1:K_{\mathrm{seg}}H}),
\]
where \(\mathrm{FFN}_{\mathrm{actor}}\) is a feed-forward network applied to
each slot representation. The resulting
\(C^{(k)}_{1:K_{\mathrm{seg}}H}\) is the plan-temporal conditioning sequence used by the diffusion denoiser.
\paragraph{LLM hidden targets.}
\rev{We concatenate the historical day-level tokens and the plan-injected
future queries to form
\(Z^{(k)}=[E_{1:M};\bar Q^{(k)}_{1:K_{\mathrm{seg}}H}]\).
We pass \(Z^{(k)}+\mathrm{MLP}_{\mathrm{in}}(Z^{(k)})\) through the frozen
LLM and take its outputs at the \(K_{\mathrm{seg}}H\) future slots as
\(U^{\mathrm{LLM}}_{1:K_{\mathrm{seg}}H}
\in\mathbb{R}^{K_{\mathrm{seg}}H\times d}\).}
These hidden states are detached from the LLM computation graph and used as
teacher hidden targets for the diffusion actor. Therefore, the diffusion
actor learns to generate representations in the LLM hidden space while
the pretrained LLM backbone remains frozen.
\paragraph{Diffusion conditioning.}
The diffusion denoiser uses both a segment-level plan summary and the
slot-level plan-temporal conditioning sequence. The segment-level plan summary
is computed by averaging the nonzero plan tokens:
\[
\bar{\mathcal{P}}^{(k)}
=
\frac{1}{k}\sum_{j=1}^{k}\mathcal{P}^{(k)}_j
=
\frac{1}{k}\sum_{j=1}^{k}P_j.
\]
For each future slot, this plan summary is expanded to slot level and combined
with the corresponding plan-temporal condition:
\[
g^{(k)}_i
=
\mathrm{Proj}_{\mathrm{cond}}
\left(
[\bar{\mathcal{P}}^{(k)}; C^{(k)}_i]
\right),
\qquad i=1,\ldots,K_{\mathrm{seg}}H,
\]
where \([\cdot;\cdot]\) denotes concatenation and
\(\mathrm{Proj}_{\mathrm{cond}}(\cdot)\) is a learnable projection network to
the LLM hidden dimension. The resulting sequence
\[
G^{(k)}_{1:K_{\mathrm{seg}}H}
=
\{g^{(k)}_1,\ldots,g^{(k)}_{K_{\mathrm{seg}}H}\}
\]
is used as the final conditioning sequence for the diffusion denoiser.

\paragraph{Gaussian hidden-space diffusion.}
We apply Gaussian diffusion to the LLM hidden targets. At diffusion step
\(\tau\), the clean hidden target \(U^{\mathrm{LLM}}_{1:K_{\mathrm{seg}}H}\) is
perturbed as
\[
U^{(k)}_\tau
=
\sqrt{\bar{\alpha}_\tau}U^{\mathrm{LLM}}_{1:K_{\mathrm{seg}}H}
+
\sqrt{1-\bar{\alpha}_\tau}\epsilon,
\qquad
\epsilon\sim\mathcal{N}(0,I),
\]
where \(\epsilon\) is standard Gaussian noise and
\[
\rev{\bar{\alpha}_{\tau}=\prod_{r=0}^{\tau}(1-\beta_r).}
\]
We use a linear variance schedule \(\beta_\tau\) from
\(\beta_{\min}=10^{-4}\) to \(\beta_{\max}=0.02\). The denoiser predicts the
injected noise:
\[
\hat{\epsilon}^{(k)}
=
\epsilon_\theta
\left(
U^{(k)}_\tau,\tau,G^{(k)}_{1:K_{\mathrm{seg}}H}
\right),
\]
where \(\epsilon_\theta(\cdot)\) is a per-token MLP denoiser conditioned on the
noisy hidden state, the diffusion step, and the conditioning sequence.

In implementation, the diffusion step \(\tau\) is encoded by a sinusoidal
timestep embedding \(\mathrm{TimeEmb}(\tau)\), which is projected to the hidden
dimension by \(\mathrm{MLP}_{\tau}\). The conditioning vector \(g^{(k)}_i\) is
also projected by \(\mathrm{MLP}_{c}\). For each future slot \(i\), the denoiser
input is
\[
h^{(k)}_i
=
U^{(k)}_{\tau,i}
+
\mathrm{MLP}_{\tau}(\mathrm{TimeEmb}(\tau))
+
\mathrm{MLP}_{c}(g^{(k)}_i),
\]
where \(\mathrm{MLP}_{\tau}\) and \(\mathrm{MLP}_{c}\) are learnable projection
networks. The predicted noise is
\[
\hat{\epsilon}^{(k)}_i
=
\mathrm{MLP}_{\mathrm{denoise}}
\left(
\mathrm{LN}_{\mathrm{denoise}}(h^{(k)}_i)
\right),
\]
where \(\mathrm{LN}_{\mathrm{denoise}}\) is layer normalization and
\(\mathrm{MLP}_{\mathrm{denoise}}\) is the final per-token denoising network.
The denoised hidden representation is recovered by
\[
\hat{U}^{(k)}_0
=
\frac{
U^{(k)}_\tau-\sqrt{1-\bar{\alpha}_\tau}\hat{\epsilon}^{(k)}
}{
\sqrt{\bar{\alpha}_\tau}+\varepsilon
},
\]
where \(\varepsilon\) is a small numerical constant for stability. The denoised
hidden states are projected to location logits:
\[
O^{(k)}_i
=
W_o\hat{U}^{(k)}_{0,i}+b_o,
\]
where \(W_o\) and \(b_o\) are trainable output projection parameters mapping
hidden representations to the location set.

\paragraph{Progressive noise schedule.}
To stabilize hidden-space diffusion training, we progressively increase the
maximum diffusion timestep used during training. Early in training, the actor
denoises nearly clean hidden states; later, it is exposed to stronger noise. Let \(n\) denote the global training step and \(T\) denote the total number of diffusion steps. 
We sample
\[
\tau\sim \mathrm{Uniform}\{0,\ldots,T_n-1\},
\]
where \(T_n\) is the maximum timestep available at training step \(n\):
\[
T_n=
\begin{cases}
1, & n<1000,\\
10, & 1000\leq n<2000,\\
50, & 2000\leq n<4000,\\
100, & 4000\leq n<8000,\\
200, & 8000\leq n<16000,\\
\min(300,T), & n\geq 16000.
\end{cases}
\]
This curriculum gradually increases denoising difficulty and improves stability
during early training.

\paragraph{Valid-horizon masking.}
For a candidate or executed horizon \(k\), only the first \(kH\) positions are
valid. We define a valid-horizon mask
\(m^{(k)}\in\{0,1\}^{K_{\mathrm{seg}}H}\) as
\[
m_i^{(k)}
=
\begin{cases}
1, & i\leq kH,\\
0, & i>kH.
\end{cases}
\]
Both the classification and diffusion losses are weighted by this mask, so
positions beyond \(kH\) do not contribute to the candidate loss or the emitted
segment.

\paragraph{Inference.}
At inference, we fix $t=0$, sample the noise once, and apply the denoiser once to refine the future hidden representations produced by the frozen LLM. 
\rev{This is the first step of the noise schedule, with a coefficient of $\sqrt{1-\bar{\alpha}_0}=0.01$ on the sampled Gaussian noise.}
No iterative reverse diffusion chain is used.

\subsection{Learning Objectives}
\label{app:learning-objectives}

\paragraph{Frozen and trainable components.}
The day-level historical tokens and future temporal queries are processed by a
pretrained LLM backbone for contextual sequence modeling. The LLM parameters
are kept frozen throughout learning. All mobility-specific components,
including the embedding projections, day-level aggregation, planner, critic,
diffusion actor, and output classifier, remain trainable and are updated through
the learning objectives defined below.

\paragraph{Segment-level critic supervision.}
\rev{We supervise the critic with the candidate horizon that minimizes the mean per-slot cross-entropy against ground-truth locations for the current segment.} For each candidate
horizon \(k\), we apply the corresponding masked plan condition
\(\mathcal{P}^{(k)}\), run the actor on the fixed \(K_{\mathrm{seg}}\)-day
canvas, and obtain location logits \(O^{(k)}_{1:K_{\mathrm{seg}}H}\). We then
evaluate the candidate by computing the average classification loss over the
first \(kH\) valid positions:
\[
\mathcal{L}_{\mathrm{CE}}^{(k)}
=
\frac{1}{kH}
\sum_{i=1}^{kH}
\mathrm{CE}(O_i^{(k)}, y_i),
\]
where \(y_i\) is the ground-truth location label at future slot \(i\), and
\(\mathrm{CE}(\cdot,\cdot)\) denotes the cross-entropy loss between location
logits and the target location label. The candidate with the lowest
segment-level classification loss is treated as the oracle execution horizon:
\[
k^{\mathrm{sup}}
=
\arg\min_k
\mathcal{L}_{\mathrm{CE}}^{(k)}.
\]
\rev{We train the critic to predict $k^{\mathrm{sup}}$ from its scores $\{s_k\}$ over the candidate horizons:}
\[
\mathcal{L}_{\mathrm{critic}}
=
-\log
\frac{\exp(s_{k^{\mathrm{sup}}})}
{\sum_k \exp(s_k)}.
\]
This loss teaches the critic to select horizons that are expected to yield lower
segment-level prediction error.

\paragraph{Masked actor objectives.}
Given an executed horizon \(k\), the actor produces logits and hidden-space
diffusion outputs on the fixed \(K_{\mathrm{seg}}\)-day canvas. However, only
the first \(kH\) positions correspond to the executed segment. We therefore use
the valid-horizon mask \(m^{(k)}\) defined above. The location prediction loss
is computed only over valid positions:
\[
\mathcal{L}_{\mathrm{CE}}
=
\frac{1}{\sum_i m_i^{(k)}}
\sum_{i=1}^{K_{\mathrm{seg}}H}
m_i^{(k)}
\mathrm{CE}(O_i^{(k)},y_i).
\]
This objective trains the output classifier to predict future location
identifiers for the executed segment, while ignoring canvas positions beyond the
selected horizon.

The same valid-horizon mask is applied to the hidden-space diffusion objective.
Let \(U^{(k)}_{\tau,i}\) denote the noisy LLM hidden state at diffusion step
\(\tau\), \(\epsilon_i\) the Gaussian noise injected into slot \(i\), and
\(g_i^{(k)}\) the final diffusion conditioning vector defined in
Appendix~\ref{app:actor-details}. The diffusion loss is
\[
\mathcal{L}_{\mathrm{diff}}
=
\frac{1}{\sum_i m_i^{(k)}}
\sum_{i=1}^{K_{\mathrm{seg}}H}
m_i^{(k)}
\left\|
\epsilon_i -
\epsilon_\theta(U^{(k)}_{\tau,i},\tau,g_i^{(k)})
\right\|_2^2.
\]
This trains the diffusion actor to denoise LLM hidden representations only
within the executed segment.

The final objective combines location prediction, hidden-space diffusion, and
critic supervision:
\[
\mathcal{L}
=
\mathcal{L}_{\mathrm{CE}}
+
\lambda_{\mathrm{diff}}\mathcal{L}_{\mathrm{diff}}
+
\lambda_{\mathrm{critic}}\mathcal{L}_{\mathrm{critic}}.
\]
Here, \(\lambda_{\mathrm{diff}}\) and \(\lambda_{\mathrm{critic}}\) control the
contribution of the diffusion and critic losses.

\subsection{Overall Pipeline Pseudocode}
\label{app:pipeline-pseudocode}

\begin{algorithm}[!t]
\caption{Training with Segment-level Horizon Supervision}
\label{alg:training}
\begin{algorithmic}[1]
\Require Mini-batch of histories, daily LLM prompt embeddings, future timestamps and labels
\Require Training rollout length \(K_{\mathrm{train}}\), maximum segment length \(K_{\mathrm{seg}}\)
\State \rev{Initialize \(R\leftarrow K_{\mathrm{train}}\)}
\While{\(R>0\)}
    \State \rev{Build day-level tokens \(E_{1:M}\) from the current histories and daily prompt embeddings}
    \State Encode future queries \(Q^{(K_{\mathrm{seg}})}\) on the fixed canvas
    \State \rev{Generate plan tokens \(P_{1:K_{\mathrm{seg}}}\) from daily LLM prompt embeddings}
    \State \rev{Set \(\mathcal{K}=\{1,\ldots,\min(K_{\mathrm{seg}},R)\}\)}
    \For{\(k\in\mathcal{K}\)}
        \State Mask the plan: \(\mathcal{P}^{(k)}=\mathrm{Mask}(P_{1:K_{\mathrm{seg}}},k)\)
        \State Extract features \(\phi_k\) and compute \(s_k=C_\psi(\phi_k)\)
        \State \rev{Form \(\bar Q^{(k)}\) by adding normalized queries and normalized aligned plan tokens}
        \State \rev{Apply plan-temporal fusion to \(\bar Q^{(k)}\) and \(\mathcal{P}^{(k)}\) to obtain \(C^{(k)}\)}
        \State \rev{Build \(G^{(k)}\) from \(C^{(k)}\) and the segment plan summary}
        \State \rev{Concatenate \(Z^{(k)}=[E_{1:M};\bar Q^{(k)}]\)}
        \State \rev{Run the frozen LLM on \(Z^{(k)}+\mathrm{MLP}_{\mathrm{in}}(Z^{(k)})\) without gradients}
        \State \rev{Extract the future hidden states}
        \State \rev{Run the diffusion actor on these states with \(G^{(k)}\) without gradients}
        \State \rev{Record CE on valid slots within the first \(kH\) positions}
    \EndFor
    \State \rev{For each trajectory, set \(k^{\mathrm{sup}}\) by minimizing mean slot CE}
    \State Compute \(\mathcal{L}_{\mathrm{critic}}\) from the per-trajectory labels
    \State \rev{Set \(k^{\mathrm{act}}\) by minimizing mean CE over all valid batch slots}
    \State \rev{With probability \(\epsilon\), resample \(k^{\mathrm{act}}\) uniformly from \(\mathcal{K}\) once per batch}
    \State \rev{Run a new forward pass for \(k^{\mathrm{act}}\) with gradients}
    \State \rev{Compute \(\mathcal{L}_{\mathrm{CE}}\) and \(\mathcal{L}_{\mathrm{diff}}\) using \(m^{(k^{\mathrm{act}})}\)}
    \State Combine losses: \(\mathcal{L}=\mathcal{L}_{\mathrm{CE}}+\lambda_{\mathrm{diff}}\mathcal{L}_{\mathrm{diff}}+\lambda_{\mathrm{critic}}\mathcal{L}_{\mathrm{critic}}\)
    \State \rev{Advance the histories by \(k^{\mathrm{act}}H\) slots using predicted locations}
    \State \rev{Update \(R\leftarrow R-k^{\mathrm{act}}\)}
\EndWhile
\State Update the mobility-specific modules using the training losses
\end{algorithmic}
\end{algorithm}

\begin{algorithm}[!t]
\caption{Segment-level Rollout Inference}
\label{alg:inference}
\begin{algorithmic}[1]
\Require Historical window \(\mathcal{X}_{1:T}\), \rev{daily LLM prompt embeddings, future timestamps}
\Require Target horizon \(K\), maximum segment length \(K_{\mathrm{seg}}\)
\State Set remaining horizon \(R\leftarrow K\)
\While{\(R>0\)}
    \State \rev{Build day-level tokens \(E_{1:M}\) from the current history and daily prompt embeddings}
    \State Encode future temporal queries on the fixed canvas:
    \(Q^{(K_{\mathrm{seg}})}=\mathrm{TimeEnc}(\mathcal{T}^{(K_{\mathrm{seg}})})\)
    \State \rev{Generate plan tokens \(P_{1:K_{\mathrm{seg}}}\) from daily LLM prompt embeddings}
    \For{\(k=1,\ldots,\min(K_{\mathrm{seg}},R)\)}
        \State Construct candidate-specific plan condition:
        \(\mathcal{P}^{(k)}=\mathrm{Mask}(P_{1:K_{\mathrm{seg}}},k)\)
        \State Extract candidate feature:
        \(\phi_k=\Phi(\mathcal{X}_{1:T},\mathcal{P}^{(k)},k)\)
        \State Compute critic score:
        \(s_k=C_\psi(\phi_k)\)
    \EndFor
    \State Select execution horizon:
    \(k^\star=\arg\max_k s_k\)
    \State \rev{Form \(\bar Q^{(k^\star)}\) by adding normalized queries and normalized aligned plan tokens}
    \State \rev{Apply plan-temporal fusion to \(\bar Q^{(k^\star)}\) and \(\mathcal{P}^{(k^\star)}\) to obtain \(C^{(k^\star)}\)}
    \State Build final diffusion conditioning sequence:
    \(G^{(k^\star)}=\mathrm{Proj}_{\mathrm{cond}}([\bar{\mathcal{P}}^{(k^\star)};C^{(k^\star)}])\)
    \State \rev{Concatenate \(Z^{(k^\star)}=[E_{1:M};\bar Q^{(k^\star)}]\)}
    \State \rev{Run the frozen LLM on \(Z^{(k^\star)}+\mathrm{MLP}_{\mathrm{in}}(Z^{(k^\star)})\)}
    \State \rev{Extract the future hidden states}
    \State \rev{Refine the future states in one denoising step at \(t=0\) with \(G^{(k^\star)}\)}
    \State \rev{Project the refined states to location logits \(O^{(k^\star)}\)}
    \State Convert logits \(O^{(k^\star)}_{1:k^\star H}\) to predicted locations
    \State Recompute spatial coordinates from predicted location identifiers
    \State Advance the historical window by \(k^\star H\) slots using predicted records
    \State Update remaining horizon \(R\leftarrow R-k^\star\)
\EndWhile
\State \Return Predicted \(K\)-day mobility sequence
\end{algorithmic}
\end{algorithm}

\section{Experiment Settings}
\label{sec:ExperimentSettings}

\subsection{Dataset Details}
\label{app:dataset-details}

We use three city-level subsets from YJMob100K: Kumamoto, Sapporo, and Hiroshima. Each dataset contains anonymized user mobility trajectories over 75 days. The spatial resolution is \(500\mathrm{m}\times 500\mathrm{m}\), and the location set contains 40k discrete places. Each day is discretized into 48 time slots, corresponding to 30-minute intervals. The three datasets share the same duration, spatial resolution, and location set size, but differ in the number of users.
We report the time and storage costs of preprocessing and semantic embedding generation in Table~\ref{tab:preprocessing-cost}. 

\begin{table}[H]
\centering
\caption{Preprocessing cost across datasets.}
\label{tab:preprocessing-cost}
\begin{tabular}{lccc}
\toprule
Dataset & Users & Preprocessing Time (h) & Storage Size (GB) \\
\midrule
Kumamoto & 3k  & 3.1  & 1.6  \\
Sapporo  & 1k & 1.3 & 0.8  \\
Hiroshima & 1k & 1.3 & 0.8 \\
\bottomrule
\end{tabular}
\end{table}

\paragraph{Chronological split.}
We split each city dataset chronologically by prediction target days into training, validation, and test periods using a 70\%/20\%/10\% ratio. The historical window for each sample is taken from the days preceding its prediction target, while the split assignment is determined by the target days. This avoids label leakage: validation and test target locations are never used for model training. For the 7-to-7 long-horizon setting, where the input consists of 7 historical days and the target consists of the following 7 days, a test sample may use days 61--67 as history and days 68--74 as prediction targets. Boundary samples without a complete history or target horizon are excluded.

\subsection{Evaluation Metrics}
\label{app:metric-details}

We evaluate both slot-level location prediction and trajectory-level similarity. Let \(N\) denote the total number of evaluated future slots across all test samples. For slot \(i\), let \(y_i\) be the ground-truth location and \(\hat{\mathbf{p}}_i\) be the predicted probability distribution over the location set \(\mathcal{L}\). In a \(K\)-day forecasting task, each sample contributes \(KH\) future slots.

\paragraph{Accuracy@\(q\).}
Accuracy@\(q\) measures whether the ground-truth location appears among the top-\(q\) predicted candidates:
\[
\mathrm{Acc@}q
=
\frac{1}{N}
\sum_{i=1}^{N}
\mathbf{1}
\left(
y_i \in \mathrm{Top}\text{-}q(\hat{\mathbf{p}}_i)
\right),
\]
where \(\mathrm{Top}\text{-}q(\hat{\mathbf{p}}_i)\) denotes the set of \(q\) locations with the highest predicted probabilities at slot \(i\), and \(\mathbf{1}(\cdot)\) is the indicator function. 
Higher Accuracy@\(q\) indicates better prediction performance.

\paragraph{Mean Reciprocal Rank.}
Mean Reciprocal Rank (MRR) evaluates the rank of the ground-truth location in the predicted distribution:
\[
\mathrm{MRR}
=
\frac{1}{N}
\sum_{i=1}^{N}
\frac{1}{\mathrm{rank}_i(y_i)}.
\]
Here, \(\mathrm{rank}_i(y_i)\) is the position of \(y_i\) after sorting all candidate locations by predicted probability in descending order. A rank of 1 indicates that the ground-truth location is assigned the highest probability. Higher MRR indicates better ranking quality.

\paragraph{Dynamic Time Warping.}
Dynamic Time Warping (DTW) measures spatial alignment between the predicted and ground-truth trajectories:
\[
\mathrm{DTW}(\mathcal{Y},\hat{\mathcal{Y}})
=
\min_{\pi}
\sum_{(i,j)\in\pi}
d(y_i,\hat{y}_j),
\]
where \(\pi\) is an alignment path between the two sequences that maintains chronological ordering, and \(d(y_i,\hat{y}_j)\) is the Euclidean distance between the coordinates of locations \(y_i\) and \(\hat{y}_j\). Lower DTW indicates better spatial alignment.

\paragraph{BLEU.}
BLEU measures sequence-level overlap between predicted and ground-truth location sequences:
\[
\mathrm{BLEU}
=
\mathrm{BP}
\cdot
\exp
\left(
\sum_{n=1}^{N_g}
w_n \log p_n
\right),
\]
where \(p_n\) is the modified precision of \(n\)-grams, \(w_n\) is the weight for the \(n\)-gram order, \(N_g\) is the maximum n-gram order, and \(\mathrm{BP}\) is the brevity penalty. Higher BLEU indicates stronger sequence-level agreement.

\subsection{Experiment Details}
\label{app:experiment-details}

\paragraph{Computational resources.}
All experiments are implemented in PyTorch with the Hugging Face Transformers library\footnote{\url{https://huggingface.co/docs/transformers}}. Offline prompt-derived semantic embeddings are computed once during preprocessing and reused during training and rollout. Experiments are run on a single NVIDIA Tesla V100-DGXS-32GB GPU from a DGX Station with four such GPUs, an Intel(R) Xeon(R) CPU E5-2698 v4 @ 2.20GHz, 40 logical CPUs, and 251GB system memory. The NVIDIA driver version is 570.133.07, and the CUDA version reported by \texttt{nvidia-smi} is 12.8. We use Python 3.8.10 and Transformers 4.46.3.

\paragraph{Hyperparameters.}
Hyperparameters are selected based on validation performance.
Unless otherwise specified, we use a 7-day historical window, 48 slots per day, and a maximum segment length of 3 days.
The model is trained with AdamW.
We search the learning rate over $\{1\times10^{-4}, 3\times10^{-4}, 5\times10^{-4}\}$ and weight decay over $\{0,10^{-3},10^{-2}\}$.
Batch size, dropout rate, diffusion loss weight, critic loss weight, and the number of training epochs are selected on the validation set.
All reported three-run results use seeds $\{42, 3407, 0\}$, and the checkpoint with the highest validation Acc@1 is used for evaluation.
Detailed command-line configurations and hyperparameter settings are included in the released code.

\subsection{Model Variant Details}
\label{app:variant-details}

We evaluate several PlanCAD variants to analyze the effects of critic features, horizon selection strategies, diffusion design, and frozen LLM backbone choices. 
In particular, \textsc{Critic-Traj} is a deliberately restricted trajectory-only control that removes plan-derived features while retaining the same observed trajectory statistics across candidate horizons, providing a reference for assessing the contribution of plan-dependent critic features.
Tables~\ref{tab:critic-variants}--\ref{tab:backbone-variants} summarize the variant definitions.

\begin{table}[H]
\centering
\caption{Horizon selection and diffusion variants.}
\label{tab:selection-diffusion-variants}
\begin{tabular}{p{0.25\linewidth}p{0.68\linewidth}}
\toprule
Variant & Description \\
\midrule
\textsc{Fixed-1} 
& Always executes a one-day segment before updating the historical window. \\
\textsc{Fixed-3} 
& Always executes a three-day segment when the remaining horizon allows. \\

\textsc{Oracle} & Uses the same trained PlanCAD-Full checkpoint but replaces the critic at test time with an oracle that selects the feasible horizon $k$ minimizing the ground-truth local segment cross-entropy. \\

\textsc{No-Plan}
& Removes plan conditioning while retaining the LLM-based actor and diffusion refinement; the actor relies only on historical context and future temporal queries. \\

\textsc{No-Diff}
& Removes the diffusion actor; the model instead feeds historical context and future temporal queries into the LLM and classifies the resulting future hidden states. \\

\textsc{Matched-No-Diff} & Replaces diffusion refinement with a deterministic residual decoder using the same denoiser architecture, conditioning, and parameter count, without noise injection, $x_0$ reconstruction, or diffusion loss. \\

\textsc{Random-Noise-Diff}
& Replaces the learned hidden-space diffusion refinement with a naive random-noise variant. \\
\bottomrule
\end{tabular}
\end{table}

\begin{table}[H]
\centering
\caption{Critic feature variants. PlanCAD-Full uses the hybrid critic.}
\label{tab:critic-variants}
\begin{tabular}{p{0.25\linewidth}p{0.68\linewidth}}
\toprule
Variant & Description \\
\midrule
\textsc{Critic-Plan} 
& Uses only plan-level statistics extracted from candidate daily plan tokens. \\

\textsc{Critic-Traj} 
& Uses only trajectory-level statistics extracted from the historical mobility window. \\

\textsc{Critic-Horizon} 
& \rev{Uses the normalized candidate horizon length and the norm of the candidate plan vector as critic inputs.} \\

\textsc{Critic-Hybrid} 
& \textbf{Used in PlanCAD-Full.} Combines plan-level statistics, trajectory-level context features, and the normalized candidate horizon length for horizon scoring. \\

\bottomrule
\end{tabular}
\end{table}

\begin{table}[H]
\centering
\caption{Frozen LLM backbone variants used in PlanCAD.}
\label{tab:backbone-variants}
\begin{tabular}{p{0.42\linewidth}p{0.48\linewidth}}
\toprule
Variant & Backbone \\
\midrule
\textsc{PlanCAD-Llama-1B} (PlanCAD-Full)
& \href{https://huggingface.co/meta-llama/Llama-3.2-1B}{Llama-3.2-1B} \\

\textsc{PlanCAD-Llama-3B}
& \href{https://huggingface.co/meta-llama/Llama-3.2-3B}{Llama-3.2-3B} \\

\textsc{PlanCAD-Qwen-1.5B}
& \href{https://huggingface.co/Qwen/Qwen2.5-1.5B}{Qwen2.5-1.5B} \\

\textsc{PlanCAD-Gemma-2B}
& \href{https://huggingface.co/google/gemma-2-2b-it}{Gemma-2-2B} \\

\textsc{PlanCAD-DeepSeek-1.5B}
& \href{https://huggingface.co/deepseek-ai/DeepSeek-R1-Distill-Qwen-1.5B}
{DeepSeek-R1-Distill-Qwen-1.5B} \\
\bottomrule
\end{tabular}
\end{table}

\subsection{Execution-Mode and Lead-Day Analysis}
\label{app:lead-day-analysis}

\rev{On Kumamoto, we compare execution modes, examine accuracy by forecast lead day, and measure variation across training seeds. The clearest accuracy gains over CMHSA occur in seven-day forecasting, where PlanCAD-Full improves both mean Acc@1 and mean Acc@3.}

\rev{For the execution-mode comparison, we use two representative baselines: CMHSA as a strong accuracy baseline and Mobility-LLM as an LLM-based mobility model.}
For direct multi-day prediction, each baseline predicts the full future segment from the same observed history without autoregressive feedback.
The autoregressive baseline and PlanCAD-Full results are taken from the main experiments.

\begin{table}[H]
\centering
\caption{
Acc@1 and Acc@3 comparison of autoregressive and direct multi-day prediction. The \textbf{best} and \underline{second-best} results are highlighted.
}
\label{tab:execution-mode}
\begin{tabular}{lcccc}
\toprule
& \multicolumn{2}{c}{7-to-3}
& \multicolumn{2}{c}{7-to-7} \\
\cmidrule(lr){2-3}\cmidrule(lr){4-5}
Model / Execution Mode
& Acc@1 & Acc@3
& Acc@1 & Acc@3 \\
\midrule
CMHSA (Autoregressive)
& \textbf{28.56} & \underline{50.41} & \underline{27.91} & 50.09 \\
CMHSA (Direct Multi-day)
& 27.16 & 49.40 & 27.07 & \underline{50.41} \\
Mobility-LLM (Autoregressive)
& 20.41 & 37.93 & 16.03 & 30.14 \\
Mobility-LLM (Direct Multi-day)
& 20.07 & 41.00 & 23.80 & 45.80 \\
\midrule
PlanCAD-Full
& \underline{28.02} & \textbf{50.43} & \textbf{28.50} & \textbf{51.10} \\
\bottomrule
\end{tabular}
\end{table}

Direct multi-day prediction does not consistently improve the baselines.
For CMHSA, direct prediction reduces Acc@1 under both forecasting settings, while Acc@3 decreases under 7-to-3 and improves only slightly under 7-to-7.
Mobility-LLM benefits more from direct prediction, particularly under 7-to-7, where both Acc@1 and Acc@3 improve substantially.
Nevertheless, PlanCAD-Full achieves stronger Acc@1 and Acc@3 than the direct multi-day baselines in both settings, suggesting that its long-horizon gains cannot be explained solely by avoiding autoregressive error accumulation.

\paragraph{Lead-Day Analysis.}
We further examine whether the aggregate long-horizon improvement is concentrated on particular forecast days.
We compare PlanCAD-Full with CMHSA under both autoregressive and direct multi-day execution and report Acc@1 and Acc@3 separately for each forecast lead day in Table \ref{tab:lead-day}.

\begin{table}[H]
\centering
\caption{
Per-lead-day Acc@1 and Acc@3 comparison of PlanCAD-Full with CMHSA under autoregressive and direct multi-day execution.
The \textbf{best} and \underline{second-best} results are highlighted.}
\label{tab:lead-day}
\begin{tabular}{c|cc|cc|cc}
\toprule
& \multicolumn{2}{c|}{CMHSA (Autoregressive)}
& \multicolumn{2}{c|}{CMHSA (Direct Multi-day)}
& \multicolumn{2}{c}{PlanCAD-Full} \\
Lead Day
& Acc@1 & Acc@3
& Acc@1 & Acc@3
& Acc@1 & Acc@3 \\
\midrule
\multicolumn{7}{c}{\textit{7-to-3}} \\
\midrule
1
& \textbf{28.61} & \textbf{52.43}
& 27.56 & \underline{50.76}
& \underline{27.68} & 50.49 \\
2
& \textbf{26.10} & \textbf{46.39}
& 24.68 & 44.03
& \underline{26.02} & \underline{45.83} \\
3
& \underline{30.79} & \textbf{56.38}
& 29.33 & 53.47
& \textbf{31.30} & \underline{56.28} \\
\midrule
\multicolumn{7}{c}{\textit{7-to-7}} \\
\midrule
1
& \textbf{28.87} & \textbf{50.34}
& 26.79 & 49.74
& \underline{27.20} & \underline{49.99} \\
2
& \underline{25.24} & 44.27
& 24.06 & \underline{44.35}
& \textbf{26.10} & \textbf{46.45} \\
3
& \underline{30.05} & \underline{54.52}
& 28.55 & 52.65
& \textbf{31.74} & \textbf{55.53} \\
4
& \textbf{29.11} & 50.33
& 27.50 & \textbf{51.59}
& \underline{28.58} & \underline{51.47} \\
5
& \underline{28.20} & \underline{50.75}
& 27.56 & 50.58
& \textbf{28.25} & \textbf{51.23} \\
6
& \underline{27.02} & 49.18
& 26.87 & \textbf{51.91}
& \textbf{27.24} & \underline{50.39} \\
7
& \underline{28.41} & 51.61
& 28.13 & \underline{51.75}
& \textbf{28.97} & \textbf{52.59} \\
\bottomrule
\end{tabular}
\end{table}

PlanCAD-Full remains competitive with autoregressive CMHSA across lead days and consistently outperforms direct multi-day CMHSA in Acc@1.
Under 7-to-7, PlanCAD-Full achieves the best Acc@1 on five of seven lead days and the best Acc@3 on four days, including both metrics on Days~2, 3, 5, and 7.
Under 7-to-3, autoregressive CMHSA remains stronger on most lead-day metrics, while PlanCAD-Full achieves the best Acc@1 on Day~3.
These results suggest that PlanCAD's gains become more evident over the longer forecasting horizon and are sustained across multiple forecast days rather than being driven by a small subset of the prediction horizon.

\paragraph{\rev{Significance tests with CMHSA.}}
\rev{We compare PlanCAD-Full with autoregressive CMHSA using three independent training runs per model. Table~\ref{tab:kumamoto-seed-accuracy} reports mean accuracy and sample standard deviations for 7-to-3 and 7-to-7 forecasting. We use two-sided Welch $t$-tests to compare the means.}

\begin{table}[t]
\centering
\caption{\rev{Accuracy across three training seeds per model on Kumamoto. Accuracy means are in percent, and sample standard deviations and mean differences are in percentage points. The difference is PlanCAD-Full minus CMHSA.}}
\label{tab:kumamoto-seed-accuracy}
{\color{black}
\resizebox{\linewidth}{!}{%
\begin{tabular}{@{}llrrrr@{}}
\toprule
Forecast setting & Metric & CMHSA (mean $\pm$ SD) &
PlanCAD-Full (mean $\pm$ SD) & Difference & Welch $p$ \\
\midrule
7-to-3 & Acc@1 & $28.56 \pm 0.16$ & $28.02 \pm 0.20$ & $-0.54$ & $0.0236$ \\
7-to-3 & Acc@3 & $50.41 \pm 0.18$ & $50.43 \pm 0.32$ & $+0.02$ & $0.9305$ \\
7-to-7 & Acc@1 & $27.91 \pm 0.11$ & $28.50 \pm 0.26$ & $+0.59$ & $0.0432$ \\
7-to-7 & Acc@3 & $50.09 \pm 0.12$ & $51.10 \pm 0.15$ & $+1.01$ & $0.0010$ \\
\bottomrule
\end{tabular}%
}
}
\end{table}

\rev{In seven-day forecasting, PlanCAD-Full improved Acc@1 by 0.59 percentage points and Acc@3 by 1.01 points over autoregressive CMHSA. Both differences were significant at the 0.05 level in the respective Welch tests. In three-day forecasting, CMHSA led in Acc@1 by 0.54 percentage points ($p=0.0236$), and the Acc@3 difference was 0.02 points ($p=0.9305$).}

\subsection{Detailed Geographical Evaluation}
\label{appdix:GeographicalEvaluation}
We provide the complete geographical evaluation results across Kumamoto, Sapporo, and Hiroshima in Table~\ref{tab:geographical-results}.
In addition to slot-level accuracy reported in the main text, we evaluate ranking quality and trajectory-level geographical consistency using MRR, BLEU, and DTW under both 7-to-3 and 7-to-7 forecasting settings.

\label{app:trajectory-level-evaluation}
\begin{table*}[!t]
\centering
\caption{
Geographical evaluation on three datasets.
We report MRR, BLEU, and DTW under 7-to-3 and 7-to-7 forecasting settings.
Higher is better for MRR and BLEU; lower is better for DTW.
The \textbf{best} and \underline{second-best} results are highlighted.
}
\label{tab:geographical-results}
\resizebox{\textwidth}{!}{
\begin{tabular}{lccc|ccc|ccc}
\toprule
\multicolumn{10}{c}{\textbf{7-to-3}} \\
\midrule
& \multicolumn{3}{c|}{Kumamoto}
& \multicolumn{3}{c|}{Sapporo}
& \multicolumn{3}{c}{Hiroshima} \\
\cmidrule(lr){2-4}
\cmidrule(lr){5-7}
\cmidrule(lr){8-10}
Model
& MRR & BLEU & DTW
& MRR & BLEU & DTW
& MRR & BLEU & DTW \\
\midrule
LSTM
& 0.3540 & 13.69 & 5399.4
& 0.3253 & 16.06 & 4769.5
& 0.3344 & 15.93 & 6060.4 \\
DeepMove
& 0.3925 & \textbf{16.32} & 6165.4
& 0.3810 & 17.63 & 4100.7
& 0.3587 & 15.96 & 5553.5 \\
PatchTST
& 0.3938 & \underline{14.53} & 5254.0
& \textbf{0.4139} & 18.00 & \textbf{3917.9}
& \underline{0.4137} & 17.76 & 5102.9 \\
iTransformer
& 0.3812 & 8.49 & 5731.0
& 0.3965 & 8.25 & 5524.0
& 0.3827 & 8.04 & 5727.0 \\
ST-MoE-BERT
& 0.3518 & 6.97 & 6600.0
& 0.3930 & 16.60 & 4040.3
& 0.3870 & 15.29 & 5412.0 \\
PMT
& 0.4032 & 11.00 & \underline{4922.0}
& 0.3971 & 16.29 & 4016.9
& 0.3973 & 15.53 & 5223.2 \\
COLA
& 0.3972 & 12.19 & 5332.0
& \underline{0.4090} & \textbf{21.17} & 3968.5
& 0.4127 & \textbf{20.78} & \textbf{5030.4} \\
CMHSA
& \textbf{0.4144} & 14.06 & \textbf{4791.0}
& 0.4021 & \underline{19.47} & \underline{3967.5}
& 0.4039 & \underline{19.07} & \underline{5096.2} \\
Mobility-LLM
& 0.3097 & 12.06 & 14727.0
& 0.3047 & 15.02 & 7810.0
& 0.2983 & 13.98 & 7101.0 \\
\midrule
PlanCAD-Full
& \underline{0.4042} & 13.99 & 5667.4
& 0.4074 & 12.85 & 5543.4
& \textbf{0.4153} & 13.33 & 5405.2 \\

\midrule
\multicolumn{10}{c}{\textbf{7-to-7}} \\
\midrule
& \multicolumn{3}{c|}{Kumamoto}
& \multicolumn{3}{c|}{Sapporo}
& \multicolumn{3}{c}{Hiroshima} \\
\cmidrule(lr){2-4}
\cmidrule(lr){5-7}
\cmidrule(lr){8-10}
Model
& MRR & BLEU & DTW
& MRR & BLEU & DTW
& MRR & BLEU & DTW \\
\midrule
LSTM
& 0.3219 & 12.74 & 6371.0
& 0.2864 & 15.21 & 5419.1
& 0.2964 & 14.59 & 7286.9 \\
DeepMove
& 0.3918 & \underline{16.46} & \textbf{4705.3}
& 0.3542 & 15.85 & 4571.9
& 0.3322 & 14.15 & 6369.5 \\
PatchTST
& 0.4066 & 15.44 & 4838.0
& \underline{0.4032} & 16.11 & \underline{4146.6}
& 0.3987 & \underline{16.11} & 6400.7 \\
iTransformer
& 0.3856 & 8.28 & 5466.0
& 0.3921 & 7.65 & 5231.0
& 0.3782 & 7.49 & 5768.0 \\
ST-MoE-BERT
& 0.3386 & 6.99 & 6555.0
& 0.3226 & 8.27 & 7047.0
& 0.3791 & 13.83 & \textbf{4364.7} \\
PMT
& 0.4118 & 11.94 & 4815.0
& 0.3821 & 13.92 & 4351.7
& 0.3847 & 13.40 & 5643.6 \\
COLA
& 0.4023 & 11.68 & 5051.0
& 0.4028 & \textbf{19.02} & \textbf{4112.6}
& \underline{0.4092} & \textbf{19.03} & 5200.7 \\
CMHSA
& \textbf{0.4120} & 13.21 & \underline{4767.0}
& 0.3909 & 16.18 & 4223.7
& 0.3962 & 16.03 & 5410.5 \\
Mobility-LLM
& 0.2497 & 13.09 & 19448.0
& 0.3493 & \underline{18.09} & 8672.2
& 0.3128 & 15.03 & 14844.0 \\
\midrule
PlanCAD-Full
& \underline{0.4115} & \textbf{16.73} & 5479.9
& \textbf{0.4114} & 14.81 & 5248.5
& \textbf{0.4181} & 15.16 & \underline{4727.6} \\
\bottomrule
\end{tabular}
}
\end{table*}

Overall, the detailed results are consistent with the observations in the main text.
\rev{PlanCAD-Full achieves the best MRR on Hiroshima under both forecasting settings and on Sapporo under 7-to-7. On Kumamoto 7-to-7, it ranks third in both MRR and BLEU.}
Although the strongest method varies across geographical metrics and datasets, PlanCAD-Full maintains competitive ranking and trajectory-level performance across both forecasting horizons.

\subsection{Additional Analysis of Diffusion Refinement}
\label{app:diffusion-analysis}

\rev{To assess diffusion refinement, we vary the diffusion timestep and apply Gaussian perturbations to future hidden representations. We further compare PlanCAD-Full and \textsc{Matched-No-Diff} by forecast day in standard rollouts, under shared histories containing naturally occurring prediction errors, and at frequently visited locations. PlanCAD-Full achieves higher accuracy under strong latent perturbations, on day 3 in both the standard and shared-history evaluations, and when users visit their most frequent location. These findings support our choice of single-step diffusion refinement for multi-day mobility forecasting.}

\paragraph{Diffusion Timestep Sensitivity.}
We first vary the diffusion timestep $t$, which controls the corruption level of the future hidden representation, while keeping the remaining model configuration fixed.
Table~\ref{tab:diffusion-timestep} shows that the forecasting performance remains relatively stable under small to moderate diffusion timesteps in both forecasting settings.
As $t$ becomes large, Acc@1, Acc@3, and MRR gradually decrease, consistent with the increasing difficulty of recovering more strongly perturbed hidden representations.
This behavior indicates that the learned diffusion actor can effectively refine representations over a range of moderate corruption levels.

\begin{table}[t]
\centering
\caption{Sensitivity to the diffusion timestep $t$ under 7-to-3 and 7-to-7 forecasting.
Each row evaluates the same trained checkpoint at a fixed diffusion timestep; no iterative reverse chain is performed.}
\label{tab:diffusion-timestep}
\resizebox{\linewidth}{!}{
\begin{tabular}{c|ccccc|ccccc}
\toprule
& \multicolumn{5}{c|}{7-to-3} 
& \multicolumn{5}{c}{7-to-7} \\
$t$ 
& Acc@1 & Acc@3 & MRR & BLEU & DTW
& Acc@1 & Acc@3 & MRR & BLEU & DTW \\
\midrule
1   
& 28.23 & 50.71 & 0.4057 & 0.1361 & 5522.0
& 28.23 & 51.04 & 0.4093 & 0.1643 & 5486.2 \\
10  
& 28.18 & 50.71 & 0.4056 & 0.1355 & 5522.7
& 28.19 & 51.02 & 0.4091 & 0.1647 & 5482.8 \\
50  
& 28.25 & 50.71 & 0.4060 & 0.1372 & 5533.0
& 28.16 & 50.95 & 0.4089 & 0.1647 & 5495.1 \\
100 
& 28.23 & 50.62 & 0.4057 & 0.1394 & 5518.0
& 28.09 & 50.97 & 0.4084 & 0.1668 & 5479.5 \\
200 
& 28.03 & 50.47 & 0.4040 & 0.1460 & 5559.4
& 27.92 & 50.89 & 0.4069 & 0.1729 & 5536.8 \\
300 
& 27.67 & 50.07 & 0.4011 & 0.1563 & 5694.7
& 27.55 & 50.49 & 0.4035 & 0.1819 & 5628.0 \\
\bottomrule
\end{tabular}
}
\end{table}

\begin{table}[t]
\centering
\caption{
Acc@1 and Acc@3 sensitivity to perturbations of the future hidden representation under the 7-to-3 setting.
Both actor variants receive the same perturbed hidden representation.
}
\label{tab:latent-perturbation}
\begin{tabular}{c|cc|cc}
\toprule
& \multicolumn{2}{c|}{Diffusion}
& \multicolumn{2}{c}{Matched No-Diff} \\
$\sigma$ & Acc@1 & Acc@3 & Acc@1 & Acc@3 \\
\midrule
0.0 & 28.02 & 50.43 & 28.27 & 50.87 \\
0.5 & 27.90 & 49.94 & 27.72 & 50.19 \\
1.0 & 26.38 & 48.28 & 26.25 & 48.85 \\
1.5 & 23.76 & 44.28 & 23.44 & 44.21 \\
2.0 & 18.98 & 36.44 & 18.60 & 35.46 \\
\bottomrule
\end{tabular}
\end{table}

\paragraph{Sensitivity to Latent Perturbations.}
We further examine the response of the actor to perturbations applied directly to the future hidden representation.
Before branching into the diffusion and parameter-matched deterministic decoders, we perturb the same future hidden representation $h$ as
$h_{\mathrm{noisy}} = h + \sigma\,\mathrm{Std}(h)\epsilon$,
where $\epsilon \sim \mathcal{N}(0,I)$.
Thus, both decoders receive the same perturbed representation, enabling a controlled comparison.
Table~\ref{tab:latent-perturbation} reports 7-to-3 Acc@1 and Acc@3 across representative perturbation levels.
Both variants remain comparable under mild to moderate perturbations.
As the perturbation becomes stronger, the diffusion actor shows slightly smaller performance degradation, achieving higher Acc@1 and Acc@3 at $\sigma=1.5$ and $2.0$.
This suggests a modest robustness benefit from diffusion refinement under severe latent corruption in the 7-to-3 setting.

\paragraph{\rev{Performance under naturally occurring rollout errors}}
\rev{In standard rollouts, each model feeds its earlier location predictions back into the history whenever it replans, so prediction errors can affect later forecasts. Table~\ref{tab:diffusion-per-day} reports the Acc@1 difference by forecast day on Kumamoto 7-to-3, with each model using its learned horizon selector. PlanCAD-Full overtook \textsc{Matched-No-Diff} on day 2 and widened its lead to 0.74 percentage points on day 3, reaching 31.30\% Acc@1 versus 30.56\%.}

\begin{table}[t]
\centering
\caption{\rev{Acc@1 difference (PlanCAD-Full minus MATCHED-NO-DIFF) by forecast day on Kumamoto 7-to-3 with learned horizon selection. Differences are in percentage points and are averaged over three seeds.}}
\label{tab:diffusion-per-day}
{\color{black}
\begin{tabular}{lrrr}
\toprule
 & Day 1 & Day 2 & Day 3 \\
\midrule
Acc@1 difference & $-0.53$ & $+0.13$ & $+0.74$ \\
\bottomrule
\end{tabular}
}
\end{table}

\rev{To compare how the two models respond to the same naturally occurring errors from earlier predictions, we evaluated them using shared rollout histories. On Kumamoto 7-to-3 (seed 42), we fixed the execution horizon to one day so that both models replanned at the same points. On forecast days 2 and 3, both models received identical histories in each condition. For the earlier forecast slots in those histories, we used either ground-truth locations or predictions generated by one of the two models.}

\begin{table}[!t]
\centering
\caption{\rev{Acc@1 difference (PlanCAD-Full minus MATCHED-NO-DIFF) in percentage points under shared histories on Kumamoto 7-to-3 with daily replanning (FIXED-1, seed 42).}}
\label{tab:diffusion-shared-history}
{\color{black}
\begin{tabular}{@{}lrr@{}}
\toprule
Shared history & Day 2 & Day 3 \\
\midrule
Ground-truth locations & $-0.13$ & $+0.26$ \\
Earlier predictions from MATCHED-NO-DIFF & $+0.13$ & $+0.03$ \\
Earlier predictions from PlanCAD-Full & $+0.16$ & $+0.17$ \\
\bottomrule
\end{tabular}%
}
\end{table}

\rev{PlanCAD-Full achieved higher Acc@1 on both forecast days with either source of predicted history (Table~\ref{tab:diffusion-shared-history}). The day-3 gain observed in standard rollouts also appeared under a common replanning schedule and shared histories. Together, these results suggest that PlanCAD-Full can make better use of rollout histories containing naturally occurring prediction errors.}

\paragraph{\rev{Forecast accuracy at frequently visited locations}}
\rev{We further examined PlanCAD-Full's performance under standard forecasting conditions by focusing on frequently visited locations in Kumamoto 7-to-7 rollouts. For each test trajectory, we rank grid cells by their frequency in the seven-day input history, excluding missing records. We then evaluate two subsets of forecast slots with observed ground truth. In the first, the true cell is the highest-ranked cell. In the second, it is one of the three highest-ranked cells. Table~\ref{tab:diffusion-location-subsets} reports the top-three results across all forecast days and separately on days 2 and 3. We also compute Shannon entropy from observed location frequencies in the same seven-day input window and report Acc@1 for forecast slots from trajectories in the lowest entropy third.}

\begin{table}[!t]
\centering
\caption{\rev{Acc@1 on selected subsets of standard Kumamoto 7-to-7 rollouts with learned horizon selection (seed 42). Differences are computed as PlanCAD-Full minus MATCHED-NO-DIFF. The 95\% confidence intervals are estimated by paired bootstrap over trajectories.}}
\label{tab:diffusion-location-subsets}
{\color{black}
\setlength{\tabcolsep}{4pt}
\resizebox{\linewidth}{!}{%
\begin{tabular}{@{}lrrrr@{}}
\toprule
Subset & \shortstack{PlanCAD-Full\\(\%)} &
\shortstack{MATCHED-NO-DIFF\\(\%)} &
\shortstack{Difference\\(pp)} & \shortstack{95\% CI\\(pp)} \\
\midrule
Most frequent location & 77.42 & 73.52 & $+3.90$ & $[1.17, 6.77]$ \\
Top three locations, day 2 & 54.17 & 50.83 & $+3.34$ & $[0.51, 5.87]$ \\
Top three locations, day 3 & 57.14 & 52.16 & $+4.99$ & $[1.89, 8.38]$ \\
Top three locations, all days & 54.46 & 53.56 & $+0.90$ & $[-0.45, 2.24]$ \\
Trajectories in the lowest third of historical location entropy &
39.21 & 38.88 & $+0.33$ & $[-1.00, 1.71]$ \\
\bottomrule
\end{tabular}%
}
}
\end{table}

\rev{On the top-three subset, PlanCAD-Full improved Acc@1 by 3.34 percentage points on day 2 and 4.99 points on day 3. The pooled top-three and low-entropy trajectory subsets had smaller estimated gains, with confidence intervals spanning zero. When users were at their single most frequently visited location, PlanCAD-Full correctly predicted it in 77.42\% of slots, a gain of 3.90 percentage points over MATCHED-NO-DIFF. These location-specific gains suggest that PlanCAD-Full better anticipates visits to users' habitual destinations under standard forecasting conditions.}

\subsection{\rev{Cross-City Critic Feature Ablation}}
\label{app:critic-features-cross-city}

\rev{Table~\ref{tab:critic-features-cross-city} compares four critic feature configurations on Sapporo and Hiroshima in the 7-to-3 setting. Hybrid achieves higher BLEU and lower DTW than Horizon in both cities, and its leading Acc@1 and MRR on Kumamoto 7-to-7 support using it as the default when both trajectory quality and long-horizon accuracy matter.}

\begin{table}[!t]
\centering
\caption{\rev{Critic feature ablation on Sapporo and Hiroshima in the 7-to-3 setting (seed 42). Acc@1, Acc@3, and BLEU are reported as percentages, and MRR is reported on a 0--1 scale. Higher is better except for DTW.}}
\label{tab:critic-features-cross-city}
{\color{black}
\begin{tabular}{@{}llrrrrr@{}}
\toprule
City & Critic features & Acc@1 & Acc@3 & MRR & BLEU & DTW \\
\midrule
Sapporo & Hybrid     & 28.35 & 48.64 & 0.3967 & 11.15 & 6094 \\
        & Horizon    & 28.42 & 48.76 & 0.3968 & 10.94 & 6163 \\
        & Plan       & 28.15 & 48.80 & 0.3956 & 11.02 & 6057 \\
        & Trajectory & 27.98 & 48.80 & 0.3942 & 11.69 & 5996 \\
\midrule
Hiroshima & Hybrid     & 30.14 & 49.97 & 0.4119 & 13.85 & 5373 \\
          & Horizon    & 30.72 & 49.82 & 0.4135 & 12.91 & 5385 \\
          & Plan       & 30.72 & 50.10 & 0.4147 & 12.92 & 5373 \\
          & Trajectory & 30.40 & 49.61 & 0.4118 & 13.52 & 5363 \\
\bottomrule
\end{tabular}%
}
\end{table}

\subsection{Dispersion Analysis}
\label{app:dispersion}
For Figure~\ref{fig:result}(b), selected plan-token dispersion is grouped into five equal-frequency quantile bins, with tied boundaries merged when necessary.
Markers report mean segment-level Acc@1 within each bin, with error bars showing $\pm1$ standard error.
Normalized density curves are Gaussian kernel density estimates fitted separately for each setting with a bandwidth factor of 0.35.

\subsection{\rev{Execution Strategy Comparison}}
\label{app:execution-strategies}

\rev{To assess how execution horizon selection affects multi-day forecasting, we compare the learned critic, the local oracle, FIXED-1, and FIXED-3 on Kumamoto 7-to-7. Within each seed, all four strategies use the same checkpoint. The local oracle selects the horizon with the lowest mean per-slot cross-entropy for the current segment. FIXED-1 executes one day at a time, and FIXED-3 executes up to three days at a time. Table~\ref{tab:execution-strategies} shows that all four strategies achieve similar cross-entropy over the full seven-day rollout.}

\begin{table}[!t]
\centering
\caption{\rev{Execution strategy comparison on Kumamoto 7-to-7. Rollout cross-entropy (CE) is reported as mean $\pm$ standard deviation across seeds.}}
\label{tab:execution-strategies}
{\color{black}
\begin{tabular}{@{}lc@{}}
\toprule
Strategy & Rollout CE \\
\midrule
Learned critic & $4.717 \pm 0.047$ \\
Local oracle   & $4.717 \pm 0.047$ \\
FIXED-1        & $4.725 \pm 0.056$ \\
FIXED-3        & $4.717 \pm 0.032$ \\
\bottomrule
\end{tabular}
}
\end{table}

\rev{We next examine whether execution window length affects slot-level accuracy. We compare FIXED-1 and FIXED-3 on Sapporo and Hiroshima 7-to-3, using the same checkpoint within each comparison. FIXED-3 improves Acc@1 in all eight comparisons, with gains of 0.06--0.45 percentage points. Together, these results show that longer fixed windows can achieve comparable rollout loss and, in some settings, improve slot-level accuracy.}

\subsection{\rev{Critic Decisions and Oracle Supervision}}
\label{app:critic-decisions}

\rev{We examine which execution horizons the critic selects, how those choices compare with the oracle's given the same trajectory history, and how the oracle labels used to train the critic change over time.}

\paragraph{\rev{Horizon Selection During Rollout.}}
\rev{On the Kumamoto test set, the learned critic selects $k=1$, $k=2$, and $k=3$ in 32.2\%, 33.8\%, and 34.0\% of decisions, respectively.}

\paragraph{\rev{Comparison at Shared Decision Points.}}
\rev{Each horizon choice determines when the next decision is made. To compare the critic and the local oracle given the same history, we evaluate both at decision points along the oracle's rollout where all three horizons are feasible. In 7-to-3, this is the initial decision point. The oracle selects $k=1,2,3$ in 47.8\%, 19.7\%, and 32.5\% of those decisions in 7-to-3, and in 38.7\%, 21.7\%, and 39.6\% of eligible decisions in 7-to-7. Table~\ref{tab:critic-oracle-comparison} reports exact agreement and mean local regret. Exact agreement is the fraction of eligible decisions at which both selectors choose the same horizon. At each decision point, local regret is the per-slot cross-entropy of the segment selected by the critic minus that of the segment selected by the oracle. We average these differences across eligible decisions.}

\begin{table}[!t]
\centering
\caption{\rev{Exact horizon agreement and mean local regret on Kumamoto. Both selectors are evaluated at the same decision points along the oracle's rollout, where all three horizons are feasible.}}
\label{tab:critic-oracle-comparison}
{\color{black}
\begin{tabular}{@{}lrrr@{}}
\toprule
Setting & Seed & Exact agreement (\%) & Local regret (nats/slot) \\
\midrule
7-to-3 & 42   & 33.5 & 0.95 \\
       & 3407 & 49.0 & 0.73 \\
       & 0    & 47.5 & 0.66 \\
\midrule
7-to-7 & 42   & 40.7 & 0.79 \\
       & 3407 & 40.0 & 0.99 \\
       & 0    & 38.2 & 0.96 \\
\bottomrule
\end{tabular}
}
\end{table}

\rev{The critic matches the oracle's horizon choice in 33.5--49.0\% of eligible decisions, with mean local regret ranging from 0.66 to 0.99 nats per slot across settings and seeds.}

\paragraph{\rev{Oracle Labels During Training.}}
\rev{We track oracle labels over ten epochs in the Kumamoto 7-to-3 run with seed 42. The label proportions are 55--58\% for $k=1$, 24--26\% for $k=2$, and 18--20\% for $k=3$. Among decisions observed in all ten epochs, 63.1\% receive the same horizon label in at least eight epochs, including 33.8\% that receive the same label in all ten. The fraction of labels that change between consecutive epochs is 27.9\% between the first two epochs and ranges from 20.1\% to 23.2\% thereafter.}

\end{document}